%% file: arxiv.tex
\pdfoutput=1
\documentclass{article}
\usepackage{iclr2027_conference,times}
\iclrfinalcopy
\usepackage{amsmath,amssymb,amsthm,mathtools}
\usepackage{booktabs}
\usepackage{array}
\usepackage[ruled,vlined]{algorithm2e}
\usepackage{graphicx}
\usepackage{hyperref}
\usepackage{url}

\theoremstyle{plain}
\newtheorem{theorem}{Theorem}
\newtheorem{lemma}[theorem]{Lemma}
\newtheorem{proposition}[theorem]{Proposition}

\theoremstyle{definition}

\theoremstyle{remark}
\newtheorem{remark}[theorem]{Remark}

\newcommand{\CVaR}{\mathrm{CVaR}}
\newcommand{\VaR}{\mathrm{VaR}}
\newcommand{\E}{\mathbb{E}}
\newcommand{\Prob}{\mathbb{P}}
\newcommand{\R}{\mathbb{R}}
\newcommand{\eps}{\varepsilon}
\newcommand{\Ot}{\widetilde{O}}

\newcommand{\ket}[1]{\lvert #1 \rangle}
\newcommand{\bra}[1]{\langle #1 \rvert}
\newcommand{\braket}[2]{\langle #1 \vert #2 \rangle}
\DeclareMathOperator*{\argmax}{arg\,max}

\title{Quantum Algorithms for Risk-Sensitive Bandits: Matching Upper and Lower Bounds for Quantum CVaR Estimation}

\author{Vidur Jannapureddy\\
University of Illinois Urbana-Champaign\\
\texttt{vrj2@illinois.edu}
\And
Huan-Hsin Tseng\\
Brookhaven National Laboratory\\
\texttt{htseng@bnl.gov}}

\begin{document}

\maketitle

\begin{abstract}
Multi-armed bandit algorithms decide which option to try next when each choice both yields an outcome and reveals information. Standard methods rank options by average reward, but finance, medicine, and safety-critical control care about lower-tail performance, average performance in the worst $\alpha$ fraction of cases, formalized by the conditional value-at-risk. Quantum algorithms accelerate average-reward bandits, and risk-sensitive bandit theory is well developed classically, but the intersection has been empty. We give the first quantum algorithms for risk-sensitive bandits, with matching lower bounds. Our core primitive estimates conditional value-at-risk using quadratically fewer oracle queries than the analyzed classical sampling baseline, and an amplitude-aware refinement adds a further square-root advantage in the tail level by exploiting the fact that the estimated quantity is intrinsically small deep in the tail. Building on it we obtain best-arm identification that improves quadratically in the arm gap, a coherent variant whose query complexity matches our worst-case lower bound up to logarithmic factors, and regret with no polynomial gap dependence, with high probability and in expectation. Adversary-method lower bounds show the estimator is optimal in both parameters.
\end{abstract}

\section{Introduction}

Multi-armed bandits are the canonical model of sequential decision-making under uncertainty, and the
overwhelming majority of the literature ranks arms by expected reward. In many of the settings that
motivate the model, however, the average is the wrong objective. A portfolio, a dosing policy, or a
controller in a safety-critical loop is judged by what happens on its worst days, not on a typical
one. Risk-sensitive bandits address this by replacing the mean with a risk measure, most commonly
the conditional value-at-risk $\CVaR_\alpha$, the average reward over the worst $\alpha$-fraction of
cases, defined by the Rockafellar-Uryasev formula~\eqref{eq:ru}; when the $\alpha$-quantile carries
an atom this is not literally a conditional expectation, since the atom must be allocated
fractionally \citep{rockafellar2000optimization,artzner1999coherent}. The classical theory here is
mature \citep{cassel2018general,tamkin2019distributionally}.

Independently, quantum access to reward distributions is known to accelerate bandit learning. Given
a qsample oracle preparing a superposition whose amplitudes encode the reward distribution,
amplitude estimation \citep{brassard2002quantum} estimates a mean to accuracy $\eps$ with
$\Ot(1/\eps)$ queries rather than the classical $\Theta(1/\eps^2)$ samples, and this quadratic
advantage propagates into bandit algorithms \citep{wang2021quantum,wan2023quantum,wu2023quantum}.
Every one of these results optimizes the mean.

The intersection has been empty. To our knowledge no prior work gives quantum algorithms for
bandits under a risk objective, and the closest work on quantum CVaR estimation
\citep{skarlatos2025quantum} states that a matching lower bound for $d$-dimensional CVaR
\emph{subgradient} estimation remains open. This paper addresses the scalar CVaR-value problem in
both directions: we give algorithms, and
we prove lower bounds establishing that the core estimation primitive is optimal.

Two features of CVaR make this more than a substitution exercise. First, $\CVaR_\alpha$ is not
linear in the distribution, so the correctness arguments of classical bandit algorithms must be
checked for hidden uses of linearity, and the estimator must expose an interface that survives
composition. Second, the quantity to be estimated is intrinsically small: near the
$\alpha$-quantile the expected shortfall has magnitude $O(\alpha)$, and amplitude estimation is
cheaper for small amplitudes, which converts one factor of $\alpha$ into $\sqrt{\alpha}$. The same
fact drives our lower bound, where a CVaR gap of $\eps$ is purchased with a mass shift of only
$\alpha\eps$, leaving the oracles nearly indistinguishable.

\paragraph{Contributions.}
\begin{itemize}
\item A quantum CVaR estimator (Lemma~\ref{lem:est}) achieving $\Ot(\alpha^{-1}\eps^{-1})$ queries
via noisy ternary search on the concave Rockafellar-Uryasev objective, with explicit constants and
no density assumption, and an amplitude-aware estimator (Lemma~\ref{lem:estp}) achieving
$\Ot(\alpha^{-1/2}\eps^{-1})$ with a single logarithmic overhead, by a certified bisection on the CDF
followed by one amplitude estimate.
\item Bandit algorithms built on this primitive: best-arm identification in
$\Ot(\sum_{i \ne i^\star} \alpha^{-1/2}\Delta_i^{-1})$ queries (Theorem~\ref{thm:bai}), a
quadratic-in-gap improvement, and a regret algorithm (Theorem~\ref{thm:regret}) whose bound carries
no polynomial gap dependence at all, because the per-arm query cost and the per-query regret cancel
exactly; it holds with high probability and in expectation.
\item Lower bounds via the quantum adversary method: $\Omega(\eps^{-1}\alpha^{-1/2})$ for CVaR
estimation (Theorem~\ref{thm:lb1}), matching Lemma~\ref{lem:estp} up to logarithmic factors and, to
our knowledge, the first lower bound for scalar CVaR-value estimation; it does not settle the
$d$-dimensional subgradient bound left open by \citet{skarlatos2025quantum}. And
$\Omega(\alpha^{-1/2}\sqrt{H})$ for CVaR best-arm identification (Theorem~\ref{thm:lb2}).
\item Best-arm identification at the lower-bound rate $\Ot(\sqrt{H/\alpha})$
(Theorem~\ref{thm:vtaa}), obtained by running the amplitude-aware estimator coherently as a gapped
CVaR test inside variable-time amplitude amplification. This closes the $\sqrt{K}$ gap between
Theorems~\ref{thm:bai} and~\ref{thm:lb2} up to logarithmic factors.
\item Simulations of every algorithm we run classically, with exact amplitude-estimation statistics, on
smooth and atomic distributions, the lower-bound instances, and bandit instances
(Section~\ref{sec:exp}).
\end{itemize}

Table~\ref{tab:compare} situates the results. We are explicit throughout about a limitation shared
with the quantum-query bandit literature: the advantage is asymptotic, and Section~\ref{sec:exp}
quantifies the crossover rather than leaving it implicit.

\begin{table}[t]
\caption{Query and sample complexity for bandit learning, with
$H = \sum_{i \ne i^\star}\Delta_i^{-2}$, $\Delta_i$ the gap in the relevant objective, and all sums
over $i \ne i^\star$ since $\Delta_{i^\star}=0$. The classical CVaR rows instantiate standard
elimination and optimism analyses with Proposition~\ref{prop:classical}; they are stated
asymptotically because its universal constants are not pinned down, and they are upper bounds only,
with no matching classical lower bound claimed or cited (Appendix~\ref{app:classical}). The
superposed-arms row holds the arm index of the oracle~\eqref{eq:indexed} in superposition
(Section~\ref{sec:gap}); its $\widetilde{\Theta}$ means matching Theorem~\ref{thm:lb2} in the worst
case over gaps $\Delta_i \le 1/2$.}
\label{tab:compare}
\begin{center}
\begin{small}
\begin{tabular}{llll}
\toprule
Objective & Access & Best-arm identification & Regret \\
\midrule
Mean & classical & $\Theta(\sum_{i\ne i^\star} \Delta_i^{-2})$ & $\Theta(\sum_{i\ne i^\star} \Delta_i^{-1}\log T)$ \\
Mean & quantum & $\Ot(\sqrt{H})$ \citep{wang2021quantum} & $O(K \log T)$ \citep{wan2023quantum} \\
$\CVaR_\alpha$ & classical & $O(\sum_{i\ne i^\star} \alpha^{-1}\Delta_i^{-2})$ &
$O(\sum_{i\ne i^\star} \alpha^{-1}\Delta_i^{-1}\log T)$ \\
$\CVaR_\alpha$ & quantum & $\Ot(\sum_{i\ne i^\star} \alpha^{-1/2}\Delta_i^{-1})$ \textbf{(ours)} &
$\Ot(K\alpha^{-1/2})$ \textbf{(ours)} \\
$\CVaR_\alpha$ & superposed arms & $\widetilde{\Theta}(\sqrt{H/\alpha})$ \textbf{(ours, matching)} & \\
\midrule
\multicolumn{2}{l}{$\CVaR_\alpha$ estimation, classical} & \multicolumn{2}{l}{$O(\alpha^{-1}\eps^{-2})$ (Proposition~\ref{prop:classical})} \\
\multicolumn{2}{l}{$\CVaR_\alpha$ estimation, quantum} & \multicolumn{2}{l}{$\widetilde{\Theta}(\alpha^{-1/2}\eps^{-1})$ \textbf{(ours, matching)}} \\
\bottomrule
\end{tabular}
\end{small}
\end{center}
\end{table}

\section{Preliminaries}

\paragraph{Risk-sensitive bandits.} There are $K$ arms; arm $i$ has an unknown reward distribution
$\nu_i$ supported on $[0,1]$. Fix a tail level $\alpha \in (0,1)$ and write
$C_i := \CVaR_\alpha(\nu_i)$. We adopt the lower-tail convention, so $\CVaR_\alpha$ is the average of
the worst $\alpha$-fraction of rewards and larger is better, taken throughout in the
Rockafellar-Uryasev sense~\eqref{eq:ru}, which coincides with a conditional expectation only when
$F$ is continuous at the $\alpha$-quantile. We assume a unique optimum
$i^\star := \argmax_i C_i$ and write $\Delta_i := C_{i^\star} - C_i > 0$ and
$H := \sum_{i\ne i^\star}\Delta_i^{-2}$.

\begin{figure}[t]
\begin{center}
\includegraphics[width=\textwidth]{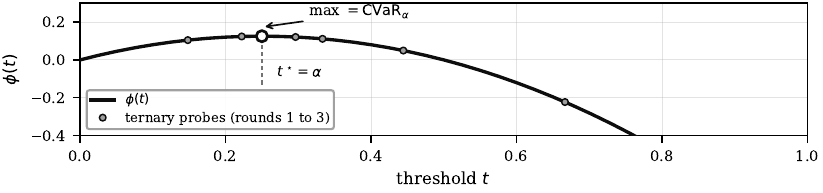}
\end{center}
\caption{The structural fact the paper turns on. The Rockafellar-Uryasev objective is concave in a
single variable, so CVaR estimation reduces to a search whose comparisons are trustworthy; each
probe is one amplitude estimation.}
\label{fig:concept}
\end{figure}

\paragraph{The Rockafellar-Uryasev form.} All of our algorithms are built on the variational
identity of \citet{rockafellar2000optimization}. For $X \sim \nu$ supported on $[0,1]$,
\begin{equation}\label{eq:ru}
\CVaR_\alpha(\nu) \;=\; \max_{t \in [0,1]} \phi(t),
\qquad
\phi(t) \;:=\; t - \tfrac{1}{\alpha}\,\E\big[(t-X)_+\big],
\end{equation}
with the maximum attained at the $\alpha$-quantile. Three properties of $\phi$ are used repeatedly,
each proved in Appendix~\ref{app:prelim}. (i) $\phi$ is concave, since $t \mapsto (t-X)_+$ is convex
and expectation preserves convexity. (ii) $\phi$ is $1/\alpha$-Lipschitz, because
$\phi'(t) = 1 - F(t)/\alpha$ for $F$ the CDF of $\nu$; this needs no density, only the CDF.
(iii) Writing $a_t := \E[(t-X)_+]$ for the quantity actually estimated,
$a_t \le \Prob(X < t) = F(t^-)$, and since $F(t^{\star-}) \le \alpha$ by definition of the quantile,
$a_{t^\star} \le \alpha$ exactly, with no continuity assumption. Property (iii) is the source of the
$\sqrt{\alpha}$ advantage; Figure~\ref{fig:concept} shows the search that concavity enables.

\paragraph{Quantum access model.} We use the standard qsample model
\citep{wang2021quantum,wan2023quantum,wu2023quantum}: for each arm $i$ a unitary $O_i$ with
$O_i\ket{0} = \sum_x \sqrt{\nu_i(x)}\,\ket{x}\ket{\psi_{i,x}}$ for arbitrary garbage states
$\ket{\psi_{i,x}}$. Access is through the single \emph{indexed} oracle
\begin{equation}\label{eq:indexed}
  \mathcal{O} \;:\; \ket{i}\ket{0} \;\longmapsto\; \ket{i}\,O_i\ket{0}
  \;=\; \ket{i}\sum_x \sqrt{\nu_i(x)}\,\ket{x}\ket{\psi_{i,x}},
\end{equation}
together with $\mathcal{O}^\dagger$ and controlled versions, one query being one use of any of these.
This generalizes the model of \citet[Eq.~2]{wang2021quantum}, which has Bernoulli rewards and no
garbage; as there, the index register may be held in superposition. Our upper bounds do not need that freedom, since Algorithms~\ref{alg:est}-\ref{alg:ucb}
always present the index register in a computational-basis state and so run verbatim given $K$
separate oracles; the lower bounds and Theorem~\ref{thm:vtaa} do use the indexed form. A classical
pull is recovered by preparing and measuring, so quantum access generalizes classical access at the
same per-query accounting, the convention under which regret is defined in
Section~\ref{sec:bandits}. Inverse access is necessary rather than merely convenient:
\citet{tang2025amplitude} show the quadratic speedup of amplitude amplification and estimation is
unattainable from forward-only access, and every result below invokes amplitude estimation.

\paragraph{Amplitude estimation.} We use canonical amplitude estimation
\citep[Theorem 12]{brassard2002quantum} as a black box. With $M$ applications of the Grover iterate,
it outputs an estimate $\tilde a$ of an amplitude $a$ satisfying
$|\tilde a - a| \le 2\pi\sqrt{a(1-a)}/M + (\pi/M)^2$ with probability at least $8/\pi^2$. Two
features matter. The error decays as $1/M$ rather than $1/\sqrt{M}$, giving the quadratic advantage
in $\eps$; and the leading term carries $\sqrt{a(1-a)}$, so estimating a \emph{small} amplitude to a
given additive accuracy is cheaper. The output is one of two grid values straddling $a$; both
satisfy the bound, so median amplification applies (Appendix~\ref{app:est}).

\section{Quantum CVaR estimation}
\label{sec:est}

\subsection{A first estimator via noisy ternary search}

Equation~\eqref{eq:ru} turns CVaR estimation into maximization of a concave univariate function, and
concavity means a two-point comparison reveals which side of the interval contains the maximizer.
Our estimator performs a ternary search on $\phi$, evaluating each probe by estimating the single
amplitude $a_t = \E[(t-X)_+]$, which one oracle call, a comparator and a payload rotation prepare.

\begin{algorithm}[t]
\SetAlgoLined\DontPrintSemicolon
\caption{\textsc{CVaREst}$(O_\nu,\alpha,\eps,\delta)$}\label{alg:est}
$R \leftarrow \lceil \ln(1/(\alpha\eps))/\ln(3/2)\rceil$;\quad
$\eta \leftarrow \eps/(2(2R+1))$;\quad
$M \leftarrow \lceil 4\pi(2R+1)/(\alpha\eps)\rceil$;\quad
$k \leftarrow \lceil 5.184\ln((2R+1)/\delta)\rceil$\;
$l \leftarrow 0$, $r \leftarrow 1$, $\mathcal{E} \leftarrow \emptyset$\;
\SetKwFunction{FEval}{Eval}
\SetKwProg{Fn}{Function}{:}{}
\Fn{\FEval{$t$}}{
  Prepare $A_t$ encoding $a_t = \E[(t-X)_+]$ as an amplitude (one oracle call, comparator, payload rotation)\;
  Run amplitude estimation with $M$ Grover iterates, $k$ times; $\hat a_t \leftarrow$ median\;
  $\hat\phi(t) \leftarrow t - \hat a_t/\alpha$; add $(t,\hat\phi(t))$ to $\mathcal{E}$; \KwRet $\hat\phi(t)$\;
}
\For{$j = 1,\dots,R$}{
  $m_1 \leftarrow l + (r-l)/3$;\quad $m_2 \leftarrow r - (r-l)/3$\;
  \lIf{\FEval{$m_1$} $\ge$ \FEval{$m_2$}}{$r \leftarrow m_2$} \lElse{$l \leftarrow m_1$}
}
\FEval{$(l+r)/2$}\;
\KwRet $\hat C \leftarrow \max\{\hat\phi(t) : (t,\hat\phi(t)) \in \mathcal{E}\}$\;
\end{algorithm}

\begin{lemma}[CVaR estimation]\label{lem:est}
Let $\eps,\delta \in (0,1)$ and $\alpha \in (0,1)$ with $\alpha\eps \le 0.1$ and
$\delta \le 1/2$. Algorithm~\ref{alg:est} outputs $\hat C$ with
$\Prob(|\hat C - \CVaR_\alpha(\nu)| \le \eps) \ge 1-\delta$ using at most
\begin{equation}
Q \;\le\; 140\,(2R+1)^2\,\frac{\ln\!\big((2R+1)/\delta\big)}{\alpha\eps}
\;=\; O\!\left(\frac{\log^2\!\big(\tfrac{1}{\alpha\eps}\big)\log\tfrac{\log(1/\alpha\eps)}{\delta}}{\alpha\eps}\right)
\end{equation}
queries, where $R = \lceil \ln(1/(\alpha\eps))/\ln(3/2)\rceil$ is the number of search rounds.
The constant $140$ is proved in Appendix~\ref{app:est} under the regime conditions stated above;
the complementary regimes $\alpha\eps > 0.1$ and $\delta > 1/2$ are not covered by it and require a
separate argument.
\end{lemma}

The proof is in Appendix~\ref{app:est}; one step is specific to the risk setting. Each probe is
accurate to $\eta := \eps/(2(2R+1))$ after median amplification, but a noisy comparison can discard
the wrong third of the interval. Concavity bounds the damage: the trisection points are a
$\tfrac12$-weighted average toward any interior maximizer, so an errant cut loses at most $2\eta$ of
objective value and losses accumulate additively rather than compounding. After $R$ rounds the
interval has width at most $\alpha\eps$, and the Lipschitz property contributes a further $\eps/2$.

Classically, a standard estimator attains accuracy $\eps$ with $O(\alpha^{-1}\eps^{-2})$ samples for
every distribution on $[0,1]$ (Proposition~\ref{prop:classical}; an upper bound for a specified
estimator, with no matching classical lower bound claimed). Lemma~\ref{lem:est} therefore improves the
$\eps$ dependence quadratically but only \emph{matches} the $\alpha^{-1}$.

\subsection{An amplitude-aware estimator, and a $\sqrt{\alpha}$ advantage}

The $\alpha^{-1}$ in Lemma~\ref{lem:est} arises because we estimate $a_t$ to additive accuracy
$\alpha\eta$ and pay $\Theta(1/(\alpha\eta))$ for it. But by property (iii) of Section 2, the
amplitude near the optimum is itself of order $\alpha$, and the error term of amplitude estimation
carries $\sqrt{a}$. Estimating an amplitude $a \approx \alpha$ to additive accuracy $\alpha\eta$
costs
\begin{equation}
M \;\approx\; \frac{2\pi\sqrt{a}}{\alpha\eta} \;\approx\; \frac{2\pi\sqrt{\alpha}}{\alpha\eta}
\;=\; \frac{2\pi}{\sqrt{\alpha}\,\eta},
\end{equation}
so one factor of $\alpha$ cancels. Realizing this requires a point at which the shortfall
amplitude is provably $O(\alpha)$ and the objective is provably near its maximum.
Algorithm~\ref{alg:estp} finds such a point by a certified bisection on the CDF, after which a single
amplitude estimate suffices.

\begin{lemma}[Amplitude-aware CVaR estimation]\label{lem:estp}
Let $\eps \in (0,1)$, $\delta \in (0,1/2]$, $\alpha \in (0,1/4]$ with $\alpha\eps \le 10^{-2}$. Algorithm~\ref{alg:estp} (Appendix~\ref{app:estp}) outputs
$\hat C$ with $\Prob(|\hat C - \CVaR_\alpha(\nu)| \le \eps) \ge 1-\delta$ using at most
\begin{equation}
Q' \;\le\; 1920\,(B+2)\,\frac{\ln((B+2)/\delta)}{\sqrt{\alpha}\,\eps}
\;=\; O\!\left(\frac{\log\tfrac{1}{\alpha\eps}\,\log\tfrac{\log(1/(\alpha\eps))}{\delta}}{\sqrt{\alpha}\,\eps}\right)
\end{equation}
queries, where $B = \lceil \log_2(4/(\alpha\eps))\rceil$ is the number of bisection rounds.
\end{lemma}

Algorithm~\ref{alg:estp} localizes the $\alpha$-quantile by a three-way bisection whose tests are
amplitude estimations of $F(m)$ at accuracy $\alpha\eps/8$, returning \textsc{low}, \textsc{high}, or
\textsc{band}. The tests are designed so that \textsc{low} certifies $F(m) < \alpha$ and \textsc{high}
certifies $F(m) > \alpha$, maintaining the invariant $F(l) < \alpha < F(r)$ and hence
$t^\star \in (l,r]$; the bisection is entered only on \textsc{low} at the origin, while \textsc{high}
and \textsc{band} there return $\CVaR_\alpha \approx 0$ immediately. The bisection stops, on a
\textsc{band} or after $B$ rounds (an \emph{atom exit}, when $F$ crosses the band between grid points,
as at an atom), at a point
$r_0$ that is already near-optimal for the Rockafellar-Uryasev objective,
$0 \le \CVaR_\alpha - \phi(r_0) \le 3\eps/8$, and at which the shortfall amplitude is small,
$a_{r_0} \le \tfrac{11}{8}\alpha$. One amplitude-aware estimate of $a_{r_0}$ to accuracy
$\tfrac58\alpha\eps$ then finishes the job; no search over $\phi$ is needed. The fine-accuracy tests are
not as expensive as they look: they need fine accuracy only where $F \le 3\alpha$, and there the
amplitude-aware cost is again $O(1/(\sqrt{\alpha}\eps))$.

Against the classical $O(\alpha^{-1}\eps^{-2})$, Lemma~\ref{lem:estp} improves both parameters,
quadratically in $\eps$ and by $\sqrt{\alpha}$ in the tail level; Theorem~\ref{thm:lb1} shows this
is optimal up to logarithmic factors.

\section{Bandit algorithms}
\label{sec:bandits}

We now compose the estimator with classical bandit schemes. The composition is legitimate because of
the following property, which we verify by inspection of the proofs in Appendix~\ref{app:bandits}.

\begin{proposition}[Interface-only composition]\label{prop:interface}
The correctness and complexity arguments for Algorithms~\ref{alg:se} and~\ref{alg:ucb} (Appendix~\ref{app:bandits}) use only:
(i) that each $C_i$ is a fixed real number, (ii) the $(\eps,\delta)$ guarantee of the estimator, and
(iii) differences $C_{i^\star} - C_i$. They never use linearity or additivity of the objective.
\end{proposition}

This matters twice: it is what makes the estimator swap sound at all, since $\CVaR_\alpha$ is not
linear in the distribution, and it means the upgrade from Lemma~\ref{lem:est} to
Lemma~\ref{lem:estp} propagates to every bound below by substitution. Throughout we use accuracy
schedule $\eps_r = 2^{-r}$ and failure allocation $\delta_{i,r} = \delta/(K r(r+1))$, so that
$\sum_{i,r}\delta_{i,r} \le \delta$ by telescoping. Both bandit algorithms start at round
\begin{equation}\label{eq:rmin}
  r_{\min} \;:=\; \max\{1,\ \lceil \log_2(100\alpha)\rceil\} \;\le\; 5 \qquad (\alpha \le 1/4),
\end{equation}
which is what keeps every estimator call inside Lemma~\ref{lem:estp}'s domain
$\alpha\eps \le 10^{-2}$. Write
$E$ for the event that every estimator call in the run meets its guarantee; $\Prob(E) \ge 1-\delta$.

\begin{theorem}[Best-arm identification]\label{thm:bai}
Let $\alpha \le 1/4$ and let Algorithm~\ref{alg:se} start at $r_{\min}$ as in
\eqref{eq:rmin}. On event $E$ it outputs $i^\star$, eliminates each suboptimal arm $i$ by
round $\bar r_i = \max\{r_{\min}, \lfloor \log_2(4/\Delta_i)\rfloor + 1\}$, and uses at most
\begin{equation}
\begin{split}
Q_A \;\le\;& \sum_{i \ne i^\star} 122880\,(B_i+2)\,
\frac{\ln\big((B_i+2) K \bar r_i(\bar r_i+1)/\delta\big)}{\sqrt{\alpha}\,\Delta_i} \\
&\;+\; 122880\,(B_\star+2)\,
\frac{\ln\big((B_\star+2) K \bar r_{\max}(\bar r_{\max}+1)/\delta\big)}{\sqrt{\alpha}\,\Delta_{\min}}
\;=\; \Ot\!\Big(\sum_{i\ne i^\star} \tfrac{1}{\sqrt{\alpha}\Delta_i}\Big)
\end{split}
\end{equation}
queries, where $B_i = \lceil \log_2(4/(\alpha\eps_{\bar r_i}))\rceil$ is the bisection count
Lemma~\ref{lem:estp} supplies at arm $i$'s terminal accuracy $\eps_{\bar r_i} = 2^{-\bar r_i}$. The
second display is the survivor's contribution: $\bar r_{\max} = \max_{i} \bar r_i$ is the last round
$i^\star$ is estimated, and $B_\star$ is $B_i$ evaluated at $\eps_{\bar r_{\max}}$. The
classical counterpart is $O(\sum_{i\ne i^\star}\alpha^{-1}\Delta_i^{-2})$.
\end{theorem}

The prefactor is Lemma~\ref{lem:estp}'s: $122880 = 1920\cdot64$, where $64$ comes from the
geometric sum starting at $r_{\min}$, which carries $2^{r_{\min}}\le32$; that start is also why $B_i$
is indexed by the arm, since terminal accuracies differ across arms.

The algorithm is successive elimination \citep{even2002pac} driven by CVaR estimates: at round $r$
every surviving arm is estimated to accuracy $\eps_r$, and any arm falling more than $2\eps_r$ below
the best surviving estimate is discarded. The optimal arm survives because
$\hat C_{i^\star} \ge C_{i^\star} - \eps_r \ge C_j - \eps_r \ge \hat C_j - 2\eps_r$. A suboptimal
arm is eliminated once $\eps_r < \Delta_i/4$ \emph{strictly}, which is why $\bar r_i$ uses a floor
plus one rather than a ceiling.

\begin{theorem}[Regret]\label{thm:regret}
Let every query present the index register of $\mathcal{O}$ in a computational-basis state, so
that each of the $T$ queries names an arm $I_t$, and let regret be the horizon-$T$ quantity
$\mathrm{Regret}(T) = \sum_{t=1}^{T}\Delta_{I_t}$. Let $\alpha\le1/4$, let
Algorithm~\ref{alg:ucb} start at $r_{\min}$ as in \eqref{eq:rmin}, and let
$T \ge Q_{\mathrm{init}}$, the deterministic cost of the $K$ initialization calls. On event $E$,
Algorithm~\ref{alg:ucb} issues exactly $T$ queries and satisfies
\begin{equation}\label{eq:regret}
\begin{split}
\mathrm{Regret}(T) \;\le\;& \sum_{i \ne i^\star} 122880\,(B_i+2)\,
\frac{\ln\big((B_i+2)K L_i(L_i+1)/\delta\big)}{\sqrt{\alpha}} \\
&\;+\; \frac{7680\,(B_s+2)\ln\big((B_s+2)K(r_s+1)(r_s+2)/\delta\big)}{\sqrt\alpha} \\
&\;=\; O\!\Big(\tfrac{K}{\sqrt{\alpha}}\log\tfrac{T}{\alpha}\log\tfrac{K\log(T/\alpha)}{\delta}\Big),
\end{split}
\end{equation}
with \emph{no polynomial dependence on any gap} $\Delta_i$, where $L_i$ is the last round arm $i$ is
played and $B_i$ is as in Theorem~\ref{thm:bai} at $\eps_{L_i}$. The second display is the terminal
term: if the next estimator call on the selected arm $s$, at round $r_s+1$, does not fit in the
remaining budget, those rounds are played on $s$ and the selection inequality bounds their regret;
$B_s$ is evaluated at $\eps_{r_s+1}$, the accuracy of that call, whose failure probability is
$\delta_{s,r_s+1}$. Moreover, run with $\delta = 1/T$, the algorithm satisfies
\begin{equation}
\E[\mathrm{Regret}(T)] \;\le\; \bar{\mathcal{B}}(T,1/T) + 1
\;=\; O\!\Big(\tfrac{K}{\sqrt{\alpha}}\log\tfrac{T}{\alpha}\log\big(KT\log\tfrac{T}{\alpha}\big)\Big),
\end{equation}
where $\bar{\mathcal{B}}(T,\delta)$ is the right-hand side of~\eqref{eq:regret} with every $L_i$ and $r_s$ replaced
by $L_T$, the last round whose estimator call fits within $T$ queries. The classical counterpart is
$O(\sum_{i\ne i^\star} \alpha^{-1}\Delta_i^{-1}\log T)$.
\end{theorem}

Both theorems assume $\alpha \le 1/4$, the domain of Lemma~\ref{lem:estp}; for $\alpha > 1/4$,
Lemma~\ref{lem:est} gives bounds of the same form up to constants and one logarithmic factor.

The cancellation is the sharpest qualitative consequence of the quadratic speedup. Under optimism a
suboptimal arm $i$ is selected only while its confidence radius exceeds $\Delta_i/2$, so it receives
$O(1/(\sqrt{\alpha}\Delta_i))$ queries, each incurring regret $\Delta_i$; the product is
$O(1/\sqrt{\alpha})$, independent of $\Delta_i$. Classically the analogous product is
$O(\alpha^{-1}\Delta_i^{-1})$, which diverges as gaps shrink. This mirrors the
$\sqrt{T}\to\log T$ improvement of \citet{wan2023quantum} for the mean, now for a risk objective.

Regret charges one unit per query, following \citet{wan2023quantum}; Theorem~\ref{thm:bai} does not
depend on this convention.

\section{Lower bounds}
\label{sec:lb}

We now show that Lemma~\ref{lem:estp} is optimal, using the quantum adversary method
\citep{ambainis2002quantum}. The construction rests on one observation about the geometry of CVaR.
For $m \in (0,\alpha]$ let $\nu_m$ place mass $m$ at $0$ and $1-m$ at $1$; the worst
$\alpha$-fraction is then all of the mass at $0$ together with $\alpha - m$ of the mass at $1$, so
\begin{equation}\label{eq:twopoint}
\CVaR_\alpha(\nu_m) \;=\; \frac{m\cdot 0 + (\alpha-m)\cdot 1}{\alpha} \;=\; 1 - \frac{m}{\alpha}.
\end{equation}
The sensitivity $\mathrm{d}C/\mathrm{d}m = -1/\alpha$ is the crux: a CVaR gap of $\eps$ is purchased
with a mass shift of only $\alpha\eps$, and since the oracle encodes $\sqrt{m}$ as an amplitude that
shift produces an even smaller angular separation. This is the structural fact that made
Lemma~\ref{lem:estp} fast, viewed from the other side.

\begin{theorem}[CVaR estimation lower bound]\label{thm:lb1}
Let $\eps \le 1/16$ and $\alpha \le 1/4$. Any quantum algorithm that, given
$\{O_\nu, O_\nu^\dagger, \text{controlled-}O_\nu\}$, outputs $\hat C$ with
$|\hat C - \CVaR_\alpha(\nu)| \le \eps$ with probability at least $2/3$ for every $\nu$ on $[0,1]$
must make at least
\begin{equation}
T \;\ge\; \frac{1}{16\,\eps\sqrt{\alpha}} \;=\; \Omega\!\left(\frac{1}{\eps\sqrt{\alpha}}\right)
\end{equation}
queries. Combined with Lemma~\ref{lem:estp}, quantum CVaR estimation is
$\widetilde{\Theta}(1/(\eps\sqrt{\alpha}))$.
\end{theorem}

\begin{proof}[Proof sketch]
Take $m_0 = \alpha/2$ and $m_1 = m_0 + 3\alpha\eps$, whose CVaRs differ by $3\eps$ by
\eqref{eq:twopoint}. Completing the oracles by a rotation inside the span of the two coin states gives
$\|O_{m_1} - O_{m_0}\| \le \theta \le 5.09\sqrt{\alpha}\,\eps$: the mass shift $\alpha\eps$ enters
the angle only as its square root. A hybrid argument over the three query types bounds the distance
between the final states by $T\theta$, while distinguishing with probability $2/3$ needs distance at
least $0.338$ (Appendix~\ref{app:lb1}).
\end{proof}

\begin{theorem}[Best-arm identification lower bound]\label{thm:lb2}
Let $\alpha \le 1/4$, let $0 < \delta < 1/2$, and let the gaps $\Delta_i \le 1/2$ be realizable
by the two-point family. Any quantum algorithm identifying the CVaR-optimal arm with probability at
least $1-\delta$ requires
\begin{equation}
T \;\ge\; c_\delta \sqrt{\frac{H}{\alpha}}, \qquad
c_\delta = \frac{1 - 2\sqrt{\delta(1-\delta)}}{9},
\qquad H = \sum_{i \ne i^\star}\Delta_i^{-2}
\end{equation}
queries, that is $T = \Omega(\alpha^{-1/2}\sqrt{H})$.
\end{theorem}

The proof adapts the weighted adversary argument of \citet{wang2021quantum}, which uses the oracle
family only through the two-by-two matrix $A(a)^\dagger A(b) - I$ at the single differing arm.
Recomputed for mass-parameterized coins, its diagonal entry is quadratic in the gap while its
off-diagonal entry is linear and carries $\sqrt{\alpha}$; the off-diagonal governs
(Appendix~\ref{app:lb2}).

\section{Closing the $\sqrt{K}$ gap}
\label{sec:gap}

Theorems~\ref{thm:bai} and~\ref{thm:lb2} agree in the tail parameter but not in structure: the upper
bound is $\sum_{i\ne i^\star} \Delta_i^{-1}$ while the lower bound is
$\sqrt{\sum_{i\ne i^\star} \Delta_i^{-2}}$, which for $K$ equal gaps differ by $\sqrt{K}$. The
difference is between estimating arms one at a time, as any elimination scheme does, and amplifying
toward the best arm in superposition. \citet{wang2021quantum} achieve $\sqrt{H}$ for the mean by the
latter route: a stagewise test built from gapped amplitude estimation (GAE), which writes a flag qubit
recording whether an arm's bias lies below a threshold, wrapped in variable-time amplitude
amplification (VTAA) \citep{ambainis2010variable,childs2017quantum,chakraborty2019power}. The
interface they need is a flag, not a clean estimate: GAE leaves arbitrary states beside the flag, and
VTAA carries them as workspace. Algorithm~\ref{alg:estp}, run without measurement, supplies that
interface for CVaR.

\begin{lemma}[Coherent gapped CVaR test]\label{lem:cgt}
Let $\alpha \le 1/4$, $\ell \in [0,1]$, $\eps \in (0,1)$ and $a \in (0, 1/\sqrt2]$. There is a unitary
$\mathrm{CGT}(\eps,a;\ell)$, making
$O\big(\frac{1}{\sqrt\alpha\,\eps}\log\frac{1}{\alpha\eps}\log\frac{\log(1/(\alpha\eps))}{a}\big)$
queries to $\mathcal{O}$, $\mathcal{O}^\dagger$ and their controlled versions, that maps, for every
arm $i$,
\[
\ket{i}\ket{0}_{\mathsf C}\ket{0}_{\mathsf P} \;\longmapsto\;
\ket{i}\big(\beta_{i,0}\ket{0}_{\mathsf C}\ket{\gamma_{i,0}}_{\mathsf P}
+ \beta_{i,1}\ket{1}_{\mathsf C}\ket{\gamma_{i,1}}_{\mathsf P}\big),
\]
with $\beta_{i,1} \le a$ if $C_i \ge \ell - \eps$ and $\beta_{i,0} \le a$ if $C_i < \ell - 2\eps$.
This is the interface of GAE \citep[Corollary~2]{wang2021quantum} with the bias replaced by $C_i$ and
the cost multiplied by $\alpha^{-1/2}$ up to logarithmic factors.
\end{lemma}

The proof (Appendix~\ref{app:gap}) runs Algorithm~\ref{alg:estp} by deferred measurement, computes
its classical processing reversibly, pads every branch to the worst-case query count, and thresholds
the final estimate into the flag. Measuring the history would reproduce the classical run, so
Lemma~\ref{lem:estp} bounds the amplitude on a wrong flag; nothing is uncomputed.

\begin{theorem}[Best-arm identification at the lower-bound rate]\label{thm:vtaa}
Let $\alpha \le 1/4$ and let the CVaR-optimal arm be unique. Given the indexed oracle
\eqref{eq:indexed} with the arm index in superposition, its inverse and controlled versions, there is
a quantum algorithm that outputs $i^\star$ with probability at least $1-\delta$ using
$\Ot\big(\sqrt{H/\alpha}\big)$ queries, where $\Ot$ hides factors polylogarithmic in $K$, $1/\delta$,
$1/\alpha$ and $1/\Delta_{\min}$. By Theorem~\ref{thm:lb2} this is optimal up to those factors in the
worst case over instances with gaps $\Delta_i \le 1/2$.
\end{theorem}

The algorithm is that of \citet{wang2021quantum} with CGT in place of GAE. Their correctness argument
uses GAE only through the flag bounds, through stages controlled on the arm index, and through the
stage schedule, so it applies with $p_i$ replaced by $C_i$, and every stopping time is multiplied by
$\alpha^{-1/2}$ up to logarithms (Appendix~\ref{app:gap} checks each use). Theorem~\ref{thm:bai}
remains useful: it runs with $K$ separate oracles under classical control, has explicit constants, and
underlies the regret algorithm, whereas Theorem~\ref{thm:vtaa} inherits large, unspecified
polylogarithmic factors from VTAA.

\section{Numerical evaluation}
\label{sec:exp}

Because the results are query-complexity bounds rather than claims about a physical device, we
evaluate them by simulation, following \citet{wu2023quantum}. Every amplitude-estimation outcome is
drawn from the exact measurement distribution of \citet{brassard2002quantum}, by enumerating all $M$
phase-register outcomes, with no truncation and no Gaussian surrogate. Query counts are fixed in
advance by $(\alpha,\eps,\delta)$ up to early exits, so they are computed, while accuracy is
stochastic and is what we measure. Appendix~\ref{app:exp} gives the distributions, instances and seeds.

\begin{figure}[t]
\begin{center}
\includegraphics[width=\textwidth]{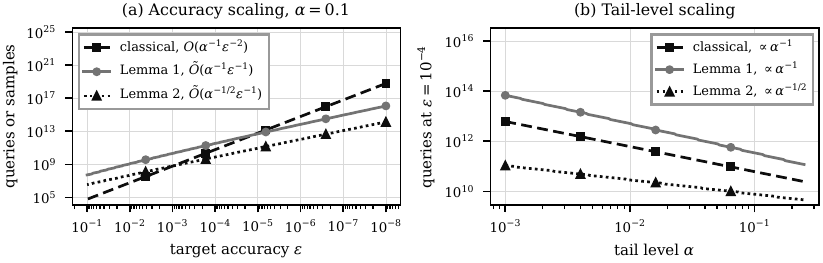}
\end{center}
\caption{Query complexity with the constants of Lemmas~\ref{lem:est} and~\ref{lem:estp} and the
classical radius of Proposition~\ref{prop:classical} at the explicit constant fixed in
Appendix~\ref{app:classical}; no fitting is involved, and series are distinguished by line style and
marker so the figure survives greyscale printing. (a) At $\alpha = 0.1$ both quantum curves have
slope $-1$ against the classical $-2$. (b) At $\eps = 10^{-4}$, Lemma~\ref{lem:estp} improves the
exponent to $\alpha^{-1/2}$ while Lemma~\ref{lem:est} matches the classical $\alpha^{-1}$.}
\label{fig:scaling}
\end{figure}

\begin{figure}[t]
\begin{center}
\includegraphics[width=\textwidth]{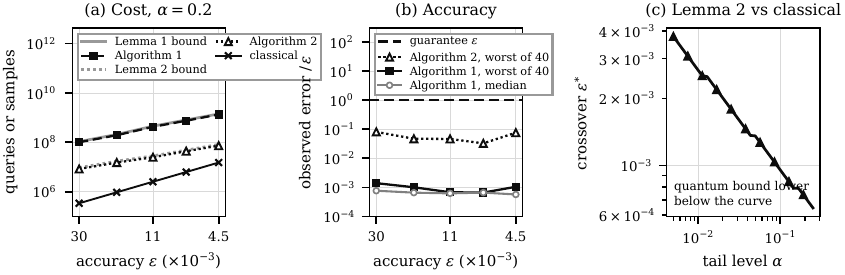}
\end{center}
\caption{The two estimators at $\alpha = 0.2$ on $X\sim\mathrm{Unif}[0,1]$, where
$\CVaR_\alpha = \alpha/2$ and the maximizer is interior. (a) Exact query counts of
Algorithms~\ref{alg:est} and~\ref{alg:estp} (markers) against the bounds of Lemmas~\ref{lem:est}
and~\ref{lem:estp} (grey), with the classical sample count of Appendix~\ref{app:classical}.
(b) Worst error over $40$ runs at each accuracy; all $400$ runs met the $\eps$ guarantee.
Algorithm~\ref{alg:est}'s margin is structural (Appendix~\ref{app:exp}); Algorithm~\ref{alg:estp}
spends most of its error budget on its final estimate. (c) The accuracy below which Lemma~\ref{lem:estp}'s
bound falls below the classical bound; a comparison of upper bounds, not of measured costs.}
\label{fig:sim}
\end{figure}

\begin{figure}[t]
\begin{center}
\includegraphics[width=\textwidth]{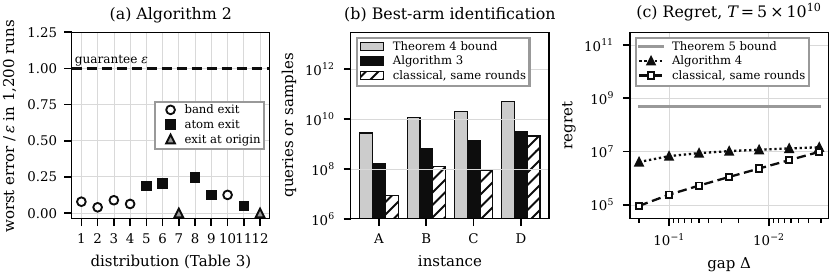}
\end{center}
\caption{(a) Worst error of Algorithm~\ref{alg:estp} over $1{,}200$ runs on each of twelve
distributions (Appendix~\ref{app:exp}), marked by its most frequent exit (distribution 2 split
evenly between band and atom); all $14{,}400$ runs were
within $\eps$. (b) Queries used by Algorithm~\ref{alg:se}, its Theorem~\ref{thm:bai} bound, and the
classical estimator run through the same rounds, on instances A to D at $\alpha=0.05$; all
$320$ runs were correct. (c) Regret of Algorithm~\ref{alg:ucb} with $K=4$ two-point arms at
$\alpha=0.05$, against the gap-free Theorem~\ref{thm:regret} bound and the classical estimator run
through the same rounds.}
\label{fig:bandits}
\end{figure}

\paragraph{Estimators.} On $X\sim\mathrm{Unif}[0,1]$ at $\alpha=0.2$ (Figure~\ref{fig:sim}),
Algorithm~\ref{alg:estp} uses $12$ to $18$ times fewer queries than Algorithm~\ref{alg:est} at equal
accuracy, each within about $12\%$ of its bound. Figure~\ref{fig:bandits}(a) tests Algorithm~\ref{alg:estp}
where its proof is delicate: point masses, an atom straddling the quantile, a CDF flat at level
$\alpha$, the two-point instances of Theorem~\ref{thm:lb1}, and an instance at the edge of the band at
the origin, for $\alpha\in\{0.2,0.05\}$ and $\eps\in\{0.05,0.02,0.01\}$. All $14{,}400$ runs were
within $\eps$, the worst at $0.245\eps$, and every exit occurred: band $5{,}475$ times, atom $6{,}362$,
origin $2{,}563$.

\paragraph{Bandits.} Algorithm~\ref{alg:se} identified the CVaR-optimal arm in all $320$ runs over
four instances with $K$ up to $20$ and smallest gap down to $0.005$, including one where the
mean-optimal arm is not CVaR-optimal, using about $6\%$ of its Theorem~\ref{thm:bai} bound; every arm
was eliminated by round $\bar r_i$. With $K=4$ and $T=5\times10^{10}$, as the gap shrinks $64$-fold the
regret of Algorithm~\ref{alg:ucb} grows $3.6$-fold, from $4.1\times10^6$ to $1.4\times10^7$, while the
classical estimator run through the same rounds grows $106$-fold. At our constants the classical
version is still cheaper at every gap and instance simulated, but the ratio falls as the gap shrinks,
from $44$ to $1.5$ in regret and to $1.5$ on identification instance D; extrapolating the regret
trend, they cross near a gap of $0.002$.

\paragraph{Crossover.} With the constants of Lemma~\ref{lem:estp} and the classical radius of
Appendix~\ref{app:classical}, the bounds cross at $\eps^{\ast} \approx 6.5\times10^{-4}$ for
$\alpha = 0.25$ and $\eps^{\ast} \approx 3.8\times10^{-3}$ for $\alpha = 0.005$
(Figure~\ref{fig:sim}(c)). Its location reflects constants, notably canonical rather than iterative
amplitude estimation, and the asymptotic separation is unaffected since the exponents differ.

\section{Implications and applications}
\label{sec:impl}

\paragraph{Where the model is realistic.} The qsample oracle, the binding assumption, is available
whenever the reward is computed by a reversible program from random bits rather than produced by nature
\citep{wang2021quantum}. This covers Monte Carlo evaluation of engineered systems, where tail risk is
the operative concern (derivative valuation, power-network reliability, controller safety), but not
physical sampling such as clinical trials.

\paragraph{Beyond CVaR.} Proposition~\ref{prop:interface} is the reusable part: any risk measure
admitting an estimator with the same $(\eps,\delta)$ interface inherits Theorems~\ref{thm:bai}
and~\ref{thm:regret}, with only the query-cost function changing, provided a single arm is optimal;
this excludes distortion risk measures in general, for which the optimal policy can mix arms.

\paragraph{Implications for the quantum bandit literature.} The regret cancellation of
Theorem~\ref{thm:regret} is not specific to CVaR: it occurs whenever cost scales with inverse
accuracy rather than its square.

\subsection{Limitations}

Collected in one place: (i) the results assume the qsample oracle of Section~\ref{sec:impl}, a
restriction inherited from all prior quantum bandit work; (ii) the speedups are asymptotic, with the
crossover quantified in Section~\ref{sec:exp}, and we claim no practical advantage at moderate
accuracy; (iii) Theorem~\ref{thm:vtaa} closes the $\sqrt{K}$ gap only up to polylogarithmic
factors, inherited unspecified from VTAA, and needs the arm index in superposition, whereas
Theorem~\ref{thm:bai} has explicit constants and needs neither;
(iv) the regret result depends on the query-charging convention of Section~\ref{sec:bandits}, though
best-arm identification does not; (v) constants are explicit but unoptimized; and (vi) the
algorithm of Theorem~\ref{thm:vtaa} is not simulated.

\section{Related work}
\label{sec:related}

\textbf{Quantum bandits.} Appendix~\ref{app:related} gives more detail.
For best-arm identification, \citet{casale2020quantum} use amplitude
amplification, and \citet{wang2021quantum} obtain $\Ot(\sqrt{H})$ queries for the mean with a matching
adversary lower bound, the template for Theorems~\ref{thm:lb2} and~\ref{thm:vtaa};
\citet{wang2023quantum} prove $\Ot(\sum_i\Delta_i^{-1})$ when each query probes one arm, and
\citet{wang2025quantum} a matching lower bound. Theorems~\ref{thm:bai} and~\ref{thm:vtaa} are the CVaR
counterparts of the one-arm and superposed-arm cases, each with a factor $\alpha^{-1/2}$.
\citet{wan2023quantum} obtain polylogarithmic regret, extended since to heavy-tailed
\citep{wu2023quantum}, convex \citep{li2022quantum}, kernelized \citep{dai2023quantum,hikima2024quantum},
Lipschitz \citep{yi2026quantum} and non-linear \citep{siam2026quantum} rewards, knapsack constraints
\citep{su2025quantum} and reinforcement learning \citep{zhong2024provably}. \citet{liu2026quantum} prove a
minimax $\Omega(K\log(T/K))$ regret lower bound, consistent with Theorem~\ref{thm:regret}; we claim no
optimality in $K$ or $T$. \citet{liu2026regret}, which appeared during our review period, show by an
$\Omega(d^{3/2}\log(1+T/d^{3/2}))$ lower bound that the $d^{3/2}$ dependence of quantum linear bandits is
necessary. All of these optimize the expectation of a fixed function of the reward, possibly under
constraints; CVaR depends on the distribution through its quantile.

\textbf{Risk-sensitive bandits.} Classical risk-aware bandits optimize mean-variance
\citep{sani2012risk}, CVaR \citep{galichet2013exploration,cassel2018general,tamkin2019distributionally,baudry2021optimal}
and mean-CVaR criteria \citep{kagrecha2019distribution}; see \citet{tan2022survey}.
\citet{agrawal2021optimal} give asymptotically optimal $\delta$-correct best-arm identification for CVaR,
VaR and mean-CVaR mixtures, including heavy-tailed arms; Theorems~\ref{thm:bai} and~\ref{thm:vtaa} are
the quantum counterpart in the bounded setting. CVaR concentration comes from
\citet{brown2007large,thomas2019concentration,bhat2019concentration,mhammedi2020pac};
Proposition~\ref{prop:classical}, which our classical baselines instantiate, takes its harder side from
the last of these. All of this work is classical.

\textbf{Quantum estimation of risk measures.} \citet{woerner2019quantum} give circuits and first-order
error estimates for risk measures including CVaR, without an end-to-end query complexity. \citet{skarlatos2025quantum} study quantum CVaR subgradient estimation and
state that a matching lower bound for the $d$-dimensional problem is open; Theorem~\ref{thm:lb1} gives
one for the scalar CVaR value, which does not settle their question. Our estimator builds on quantum
mean estimation \citep{montanaro2015quantum,hamoudi2019quantum,kothari2023mean};
Appendix~\ref{app:compare} compares CVaR estimators.

\section{Conclusion and future work}

We have given the first quantum algorithms for risk-sensitive bandits, with lower bounds proving the
core estimation primitive optimal in both accuracy and tail parameter, and best-arm identification
worst-case optimal up to logarithmic factors. The technical core is one
observation: the quantity CVaR requires estimating is intrinsically small in the tail, which yields
the $\sqrt{\alpha}$ advantage and, read in reverse, supplies the hard instance.

Natural next steps are \textbf{making Theorem~\ref{thm:vtaa} explicit}, since its polylogarithmic
factors come from VTAA and are large, and deciding whether its rate is attainable with classical
control over arms; \textbf{tightening constants}, which moves the crossover toward practical
accuracies (Appendix~\ref{app:exp}); and \textbf{broader risk measures} (Section~\ref{sec:impl}) and
\textbf{richer decision problems}, such as contextual and linear risk-sensitive bandits.

\subsubsection*{Reproducibility statement}
Complete proofs appear in Appendices~\ref{app:prelim}-\ref{app:gap}, with explicit constants
except for the polylogarithmic factors Theorem~\ref{thm:vtaa} inherits from \citet{wang2021quantum}.
The numerical evaluation is specified in Appendix~\ref{app:exp}: the seeds, the exact
amplitude-estimation sampling procedure, the scripts, and the script that checks the numerical
constants. The code for every experiment and figure, the constant checker, and the outputs of the
reported runs are in the supplementary material and in the ancillary files of the arXiv version;
Appendix~\ref{app:exp} maps each result to its script.

\subsubsection*{Acknowledgments}
This work was supported in part by the U.S. Department of Energy, Office of Science, Office of
Workforce Development for Teachers and Scientists (WDTS) under the Science Undergraduate Laboratory
Internships Program (SULI), and was performed in part at the Computational Science Initiative,
Brookhaven National Laboratory.

\bibliography{refs}
\bibliographystyle{iclr2027_conference}

\input{appendix_body}

\end{document}

%% file: appendix_body.tex
\appendix

\section{Preliminaries: proofs}\label{app:prelim}

We collect the properties of the Rockafellar-Uryasev objective
$\phi(t) = t - \tfrac{1}{\alpha}\E[(t-X)_+]$ used throughout, for $X$ supported on $[0,1]$ and
$\alpha \in (0,1)$. Let $F$ denote the CDF of $X$.

\begin{proposition}\label{prop:F}
(i) The supremum in \eqref{eq:ru} is attained in $[0,1]$, at the $\alpha$-quantile
$t^\star = \inf\{t : F(t) \ge \alpha\}$. (ii) $\phi$ is concave. (iii) $|\phi'(t)| \le 1/\alpha$
wherever the derivative exists, and $\phi$ is $1/\alpha$-Lipschitz on $[0,1]$. (iv) The payload
satisfies $a_t := \E[(t-X)_+] \le \Prob(X < t) = F(t^-)$ for $t \in [0,1]$, and
consequently $a_{t^\star} \le F(t^{\star-}) \le \alpha$ for every distribution on $[0,1]$, with or
without an atom at $t^\star$. Moreover $\mathrm{Var}\big((t^\star-X)_+\big) \le a_{t^\star} \le
\alpha$.
\end{proposition}

\begin{proof}
(i) For $t < 0$ we have $\phi(t) = t < 0 = \phi(0)$. For $t > 1$, $(t-X)_+ = t-X$, so
$\phi'(t) = 1 - 1/\alpha \le 0$. Hence the supremum is attained in $[0,1]$. Standard convex analysis
identifies the maximizer as the $\alpha$-quantile.

(ii) For each fixed $x$, $t \mapsto (t-x)_+ = \max(t-x, 0)$ is a maximum of two affine functions and
hence convex. Expectation preserves convexity, so $t \mapsto \E[(t-X)_+]$ is convex and $\phi$ is
the difference of an affine and a convex function, hence concave.

(iii) The function $g(t) := \E[(t-X)_+]$ is convex, so its one-sided derivatives exist everywhere,
and where differentiable $g'(t) = \Prob(X \le t) = F(t)$. Hence $\phi'(t) = 1 - F(t)/\alpha$. Since
$0 \le F \le 1$ we have $1 - 1/\alpha \le \phi'(t) \le 1$, so $|\phi'(t)| \le \max(1, 1/\alpha - 1)
\le 1/\alpha$ for $\alpha \le 1$. Lipschitzness follows from the subgradient bound; note that no
density is assumed.

(iv) For $t \in [0,1]$ and $X \in [0,1]$ we have $(t - X)_+ \le \mathbf{1}\{X < t\}$, since the
left side is zero when $X \ge t$ and at most $t \le 1$ otherwise. Taking expectations gives
$a_t \le \Prob(X<t) = F(t^-)$. By definition $t^\star = \inf\{t : F(t) \ge \alpha\}$, so
$F(t) < \alpha$ for every $t < t^\star$ and hence $F(t^{\star-}) \le \alpha \le F(t^\star)$; the
first inequality gives $a_{t^\star} \le \alpha$. Finally $W := (t^\star-X)_+ \in [0,1]$, so
$W^2 \le W$ and $\mathrm{Var}(W) \le \E[W^2] \le \E[W] = a_{t^\star} \le \alpha$.
\end{proof}

Property (iv) is what makes the amplitude-aware estimator possible: near $t^\star$ we have
$F(t^\star) \approx \alpha$, so the amplitude being estimated is itself of order $\alpha$.

\section{Classical baselines}\label{app:classical}

We first supply the two-sided estimator guarantee the classical entries need. Throughout this
section we use the loss convention $Z := 1-X \in [0,1]$, so that the lower-tail reward CVaR of $X$
equals $1 - C_\alpha(Z)$ where $C_\alpha(Z) := \inf_\mu\{\mu + \tfrac{1}{\alpha}\E[(Z-\mu)_+]\}$ is
the upper-tail CVaR of the loss, and $\hat C_\alpha$ denotes the corresponding empirical estimator
$\inf_\mu\{\mu + \tfrac{1}{n\alpha}\sum_i (Z_i-\mu)_+\}$.

\begin{proposition}[Two-sided classical CVaR estimation]\label{prop:classical}
There are universal constants $c, c' > 0$ such that for every distribution on $[0,1]$, with or
without atoms, every $\alpha \in (0,1)$ and every $\delta \in (0,1)$,
\[
  \Prob\left(\big|\hat C_\alpha - C_\alpha\big| >
    c\left[\sqrt{\frac{\ln(c'/\delta)}{\alpha n}} + \frac{\ln(c'/\delta)}{\alpha n}\right]\right)
  \;\le\; \delta .
\]
In particular $n = O\big(\ln(1/\delta)/(\alpha\eps^2)\big)$ samples suffice for accuracy $\eps$,
for $0 < \eps \le 1$.
\end{proposition}

\begin{proof}
\emph{The side $\hat C_\alpha - C_\alpha$.} Let $\mu^\star$ minimize
$\mu + \tfrac1\alpha\E[(Z-\mu)_+]$ and put $W := (Z-\mu^\star)_+ \in [0,1]$. Optimality of
$\mu^\star$ forces the right derivative $1 - \tfrac1\alpha\Prob(Z > \mu^\star) \ge 0$, that is
$\Prob(Z > \mu^\star) \le \alpha$; hence $W^2 \le W \le \mathbf{1}\{Z > \mu^\star\}$ and
$\mathrm{Var}(W) \le \E[W^2] \le \Prob(Z > \mu^\star) \le \alpha$. Taking $\mu = \mu^\star$ in the
empirical infimum,
\[
  \hat C_\alpha - C_\alpha
  \;\le\; \Big(\mu^\star + \tfrac{1}{\alpha}\overline W\Big) - \Big(\mu^\star + \tfrac{1}{\alpha}\E W\Big)
  \;=\; \frac{\overline W - \E W}{\alpha},
\]
and Bernstein's inequality with $\mathrm{Var}(W)\le\alpha$ and $W \in [0,1]$ gives
$\overline W - \E W \le \sqrt{2\alpha\ln(1/\delta)/n} + \tfrac{2}{3}\ln(1/\delta)/n$, so this side is
at most $\sqrt{2\ln(1/\delta)/(\alpha n)} + \tfrac{2}{3}\ln(1/\delta)/(\alpha n)$. No continuity is
used.

\emph{The side $C_\alpha - \hat C_\alpha$.} This is the harder direction, because the empirical
minimizer is data dependent. It is exactly the content of \citet[Theorem 11]{mhammedi2020pac}, proved
for bounded $Z$ with no continuity assumption, and with $\alpha$ inside the square root: their bound
is of the form $\sqrt{12\,C_\alpha\ln(1/\delta)/(5\alpha n)} \vee O(1/(\alpha n)) +
C_\alpha\big(\sqrt{\ln(1/\delta)/(\alpha n)} + 3\ln(1/\delta)/(\alpha n)\big)$, which for
$Z\in[0,1]$ has the stated form. Combining the two sides and translating back through $Z = 1-X$
gives the proposition.
\end{proof}

The classical entries of Table~\ref{tab:compare} are obtained by instantiating standard schemes
with the two-sided guarantee of Proposition~\ref{prop:classical}: writing
\[
  \beta(n,\delta) \;:=\; c\left[\sqrt{\frac{\ln(c'/\delta)}{\alpha n}} + \frac{\ln(c'/\delta)}{\alpha n}\right]
\]
for the confidence radius it supplies, $n = O(\ln(1/\delta)/(\alpha\eps^2))$ samples suffice for
accuracy $\eps$ when $0<\eps\le1$. We state the resulting classical counts asymptotically, because the
universal constants $c,c'$ have not been pinned down: the elementary side of
Proposition~\ref{prop:classical} gives $\sqrt{2\ln(1/\delta)/(\alpha n)}+\tfrac23\ln(1/\delta)/(\alpha n)$
explicitly, but the opposite side is imported from \citet[Theorem 11]{mhammedi2020pac} and its explicit
constants would have to be traced through. Note that $\beta$ carries a linear term in
$\ln(1/\delta)/(\alpha n)$ that a pure $\sqrt{\cdot}$ radius does not.
Figures~\ref{fig:scaling} to~\ref{fig:bandits} require a numerical classical constant, which
Proposition~\ref{prop:classical} does not supply. We fix one by convention rather than by proof: the
radius $3\sqrt{x} + \tfrac{10}{3}x$ with $x := \ln(3/\delta)/(\alpha n)$ gives
$n \ge 15\ln(3/\delta)/(\alpha\eps^2)$ for $0 < \eps \le 1$; it is consistent with the elementary
side proved above and with the shape of \citet[Theorem 11]{mhammedi2020pac}, and we have verified
numerically that it implies $|\hat C_\alpha - C_\alpha| \le \eps$. We have not traced the explicit
constants of that theorem, so we do not state it as proved. It is used only for the classical
reference curves in Figures~\ref{fig:scaling} to~\ref{fig:bandits}, including the crossover in
Figure~\ref{fig:sim}(c); no claim in the paper depends on it.

We record the resulting bounds.

\paragraph{Classical CVaR successive elimination.} An arm is eliminated once its confidence radius
falls below $\Delta_i/4$, that is once $\beta(n_i,\delta') \le \Delta_i/4$, giving
$n_i = O\big(\ln(1/\delta')/(\alpha \Delta_i^2)\big)$ pulls and total
$O\big(\sum_{i \ne i^\star} \alpha^{-1}\Delta_i^{-2}\log(K\log(1/\Delta_i)/\delta)\big)$.

\paragraph{Classical CVaR-UCB.} With confidence radius $\beta(n,\delta')$ as above
and $\delta' = \Theta(1/T)$, arm $i$ ceases to be selected once $\beta(n_i) \le \Delta_i/2$, that is
after $n_i = O\big(\ln(T)/(\alpha\Delta_i^2)\big)$ pulls, each incurring regret $\Delta_i$. The
total is $O\big(\sum_{i \ne i^\star} \ln(T)/(\alpha\Delta_i)\big)$.

The classical entries above are upper bounds on the cost of specified classical algorithms,
obtained from Proposition~\ref{prop:classical}. They are not information-theoretic lower bounds: we do
not claim, and do not cite, any matching classical lower bound for CVaR estimation or for
CVaR bandits.

\section{Proof of Lemma~\ref{lem:est}}\label{app:est}

\paragraph{Amplitude estimation, stated carefully.}
We use \citet[Theorem 12]{brassard2002quantum}. With $M$ applications of the Grover iterate, and
with probability at least $8/\pi^2 \approx 0.8106$, the procedure outputs one of two grid values
$\tilde a \in \{\tilde a_1, \tilde a_2\}$ straddling the true amplitude $a$, both of which satisfy
\begin{equation}\label{eq:bhmt}
|\tilde a_i - a| \;\le\; \frac{2\pi\sqrt{a(1-a)}}{M} + \left(\frac{\pi}{M}\right)^2 .
\end{equation}
Boundary cases are exact: if $a = 0$ the output is $0$ with certainty, and if $a=1$ and $M$ is even
the output is $1$ with certainty. Each run uses at most $2M+1$ oracle queries, one initial state
preparation plus $M$ Grover iterates each invoking $A_t$ and $A_t^\dagger$ once.

\begin{lemma}[Median amplification with a two-valued guarantee]\label{lem:median}
Fix $\beta > 0$ and let $G_\beta := \{a' : |a'-a| \le \beta\}$. Suppose each of $k$ independent runs
lands in $G_\beta$ with probability at least $8/\pi^2$. Then the median of the $k$ outputs lies in
$G_\beta$ except with probability at most $\exp(-0.19291\,k)$, so $k \ge 5.184\ln(1/\delta')$
suffices for failure probability $\delta'$.
\end{lemma}

\begin{proof}
$G_\beta$ is an interval. Order the $k$ outputs. If strictly more than $k/2$ of them lie in
$G_\beta$, then the median, being a middle order statistic, is bracketed by elements of $G_\beta$:
there are too few bad runs to occupy the median position from either side. Hence the median lies in
$G_\beta$. This is where the two-valued nature of \eqref{eq:bhmt} is absorbed; good runs may split
between $\tilde a_1$ and $\tilde a_2$, but both lie in the same interval. The median therefore fails
only if at least $k/2$ runs are bad, each bad with probability at most $1 - 8/\pi^2 = 0.1894$. By
Hoeffding's inequality,
$\Prob(\mathrm{Bin}(k, 0.1894) \ge k/2) \le \exp(-2k(0.5-0.1894)^2) = \exp(-0.19291 k)$.
Solving $\exp(-0.19291k) \le \delta'$ gives $k \ge \ln(1/\delta')/0.19291 = 5.184\ln(1/\delta')$.
\end{proof}

\begin{proof}[Proof of Lemma~\ref{lem:est}]
Set $R = \lceil \ln(1/(\alpha\eps))/\ln(3/2)\rceil$, $\eta = \eps/(2(2R+1))$,
$M = \lceil 4\pi(2R+1)/(\alpha\eps)\rceil$, $k = \lceil 5.184\ln((2R+1)/\delta)\rceil$.

\emph{Step 1 (per-evaluation accuracy).} Set $\beta = \alpha\eta$. Since $a(1-a) \le 1/4$,
\eqref{eq:bhmt} gives error at most $\pi/M + \pi^2/M^2$. For $M \ge 2\pi/\beta$ with $\beta \le 2$
we have $\pi/M \le \beta/2$ and $\pi^2/M^2 \le \beta^2/4 \le \beta/2$, so a single run lands in
$G_\beta$ with probability at least $8/\pi^2$. By Lemma~\ref{lem:median} with
$\delta' = \delta/(2R+1)$, the median estimate satisfies $|\hat a_t - a_t| \le \alpha\eta$ except
with probability $\delta/(2R+1)$. Hence
$|\hat\phi(t) - \phi(t)| = |\hat a_t - a_t|/\alpha \le \eta$. A union bound over the $2R+1$
evaluations gives that all evaluations are $\eta$-accurate with probability at least $1-\delta$.
Condition on this event.

\emph{Step 2 (errant cuts lose at most $2\eta$).} Consider a round on $[l,r]$ with trisection points
$m_1 < m_2$ and let $\tau \in [l,r]$ attain $V := \max_{[l,r]}\phi$. If $\tau$ lies in the kept
interval there is nothing to prove. Suppose $\tau > m_2$ but the algorithm keeps $[l,m_2]$, so
$\hat\phi(m_1) \ge \hat\phi(m_2)$ and hence $\phi(m_1) \ge \phi(m_2) - 2\eta$. Write $m_2$ as a
convex combination $m_2 = \lambda m_1 + (1-\lambda)\tau$. Since $m_2 - m_1 = (r-l)/3$ and
$\tau - m_1 \le r - m_1 = 2(r-l)/3$, the weight on $\tau$ is
$1-\lambda = (m_2-m_1)/(\tau-m_1) \ge 1/2$. Concavity then gives
\[
\phi(m_2) \;\ge\; \lambda\phi(m_1) + (1-\lambda)\phi(\tau) \;\ge\; \tfrac12\big(\phi(m_1)+\phi(\tau)\big)
\;\ge\; \tfrac12\big(\phi(m_2) - 2\eta + \phi(\tau)\big),
\]
whence $\phi(m_2) \ge \phi(\tau) - 2\eta = V - 2\eta$. Since $m_2$ lies in the kept interval, the
kept interval's maximum is at least $V - 2\eta$. The case $\tau < m_1$ is symmetric.

\emph{Step 3 (accumulation).} Let $V_j$ denote the maximum of $\phi$ over the round-$j$ interval, so
$V_0 = \CVaR_\alpha(\nu)$. By Step 2, $V_R \ge \CVaR_\alpha(\nu) - 2R\eta$. The final interval has
width $(2/3)^R \le \alpha\eps$ by the choice of $R$ (exact, since $R \ge \ln(1/(\alpha\eps))/\ln(3/2)$
by definition), and the evaluated midpoint $t_f$ satisfies
$|t_f - \tau_R| \le (2/3)^R/2$, so by Proposition~\ref{prop:F}(iii),
$\phi(t_f) \ge V_R - \tfrac{1}{\alpha}\cdot\tfrac{\alpha\eps}{2} = V_R - \eps/2$. Therefore
\[
\hat C \;\ge\; \hat\phi(t_f) \;\ge\; \phi(t_f) - \eta \;\ge\; \CVaR_\alpha(\nu) - (2R+1)\eta - \eps/2
\;=\; \CVaR_\alpha(\nu) - \eps,
\]
using $(2R+1)\eta = \eps/2$. For the upper side, $\hat C = \max_t \hat\phi(t) \le \max_t \phi(t) +
\eta \le \CVaR_\alpha(\nu) + \eps$.

\emph{Step 4 (query count).} There are $2R+1$ evaluations, each running $k$ amplitude estimations of
at most $2M+1$ queries, giving $Q = (2R+1)k(2M+1)$. Substituting the parameter values and using
$\alpha\eps \le 1/10$, $\delta \le 1/2$ yields
$Q \le 140(2R+1)^2\ln((2R+1)/\delta)/(\alpha\eps)$.
\end{proof}

\begin{remark}[Honest accounting of the constants]\label{rem:constants}
The constant $140$ and the $(2R+1)^2$ factor are artifacts of a uniform accuracy schedule and of
canonical rather than iterative amplitude estimation. A geometric schedule reduces the squared
logarithm to a single logarithm. We have not optimized these, and Section~\ref{sec:exp} reports the
resulting crossover explicitly rather than suppressing it. The constant $140$ is nevertheless
close to necessary: sweeping the admissible domain and maximizing over $\delta$ at the
discontinuities of $k$, the largest prefactor it must cover is $138.1$, near $\alpha = 0.119$,
$\eps = 0.84$, leaving $1.4\%$ of headroom. Both figures are reproduced by the verification
script of Appendix~\ref{app:exp}.
\end{remark}

\section{Proof of Lemma~\ref{lem:estp}}\label{app:estp}

\begin{algorithm}[h]
\SetAlgoLined\DontPrintSemicolon
\caption{\textsc{AmplitudeAwareCVaREst}$(O_\nu,\alpha,\eps,\delta)$}\label{alg:estp}
\textbf{Phase 1 (localize).} $l \leftarrow 0$, $r \leftarrow 1$\;
\SetKwFunction{FTest}{Test}
\SetKwProg{Fn}{Function}{:}{}
\Fn{\FTest{$m$}}{
  $\hat a \leftarrow$ median-amplified amplitude estimate of $F(m)$ at accuracy $\alpha\eps/8$\;
  \lIf{$\hat a < \alpha - \alpha\eps/8$}{\KwRet \textsc{low}}
  \lElseIf{$\hat a > \alpha + \alpha\eps/4$}{\KwRet \textsc{high}}
  \lElse{\KwRet \textsc{band}}
}
$s_0 \leftarrow$ \FTest{$0$}\;
\lIf{$s_0 \in \{\textsc{high}, \textsc{band}\}$}{\KwRet $0$ \tcp*[f]{$\CVaR_\alpha \le \eps/4$}}
\For{$j = 1,\dots,B := \lceil \log_2(4/(\alpha\eps))\rceil$}{
  $m \leftarrow (l+r)/2$\;
  $s \leftarrow$ \FTest{$m$}\;
  \lIf{$s$ $=$ \textsc{low}}{$l \leftarrow m$ \tcp*[f]{certifies $F(m)<\alpha$}}
  \lElseIf{$s$ $=$ \textsc{high}}{$r \leftarrow m$ \tcp*[f]{certifies $F(m)>\alpha$}}
  \lElse{$r_0 \leftarrow m$; \textbf{break}}
}
\lIf{no \textsc{band} occurred}{$r_0 \leftarrow l$ \tcp*[f]{atom exit: $r-l \le \alpha\eps/4$}}
\textbf{Phase 2 (one estimate).} $\hat a \leftarrow$ median-amplified amplitude estimate of
$a_{r_0} = \E[(r_0-X)_+]$ with $M_f$ Grover iterates\;
\KwRet $\hat C \leftarrow r_0 - \hat a/\alpha$\;
\end{algorithm}

Set
\[
  B = \Big\lceil \log_2\tfrac{4}{\alpha\eps}\Big\rceil, \qquad
  M_1 = \Big\lceil \tfrac{32\pi\sqrt{3}}{\sqrt\alpha\,\eps}\Big\rceil, \qquad
  M_f = \Big\lceil \tfrac{14}{\sqrt\alpha\,\eps}\Big\rceil, \qquad
  k = \Big\lceil 5.184\ln\tfrac{B+2}{\delta}\Big\rceil .
\]

\begin{proof}
\emph{Step 1 (soundness of the three-way test).} The test estimates the amplitude $F(m)$ using $M_1$
Grover iterates with median amplification. If $F(m) \le 3\alpha$, then by \eqref{eq:bhmt} the error
is at most
$2\pi\sqrt{3\alpha}/M_1 + (\pi/M_1)^2 \le \alpha\eps/8$
for the stated $M_1$. If instead $F(m) > 3\alpha$, then using $\sqrt{F\alpha} \le F/\sqrt{3}$ the leading term is at
most $\eps F/48$, and the second term satisfies $(\pi/M_1)^2 \le \alpha\eps^2/3072 \le \eps^2 F/9216$
because $F > 3\alpha$. Hence for $\eps \le 1$
\[
  |\hat a - F| \;\le\; F\Big(\tfrac{\eps}{48} + \tfrac{\eps^2}{9216}\Big)
  \;\le\; F\Big(\tfrac{1}{48} + \tfrac{1}{9216}\Big) \;<\; \tfrac{F}{47},
\]
so the estimate satisfies $\hat a \ge \tfrac{46}{47}F > \tfrac{138}{47}\alpha > \alpha + \alpha\eps/4$
and the test returns \textsc{high}.
 Consequently, on the good event:
\textsc{low} implies $F(m) < \alpha$; \textsc{high} implies $F(m) > \alpha$; and \textsc{band}
implies $F(m) \in [\alpha(1-\eps/4), \alpha(1+3\eps/8)]$.

\emph{Step 2 (invariant).} The bisection is entered only when $s_0 = \textsc{low}$, which
certifies $F(0) < \alpha$, so the invariant holds at initialization $l=0$, $r=1$. The updates
preserve $F(l) < \alpha < F(r)$, hence
$t^\star = \inf\{t : F(t) \ge \alpha\} \in (l,r]$ throughout. This is exactly the property that a
coarse test would fail to provide: a test certifying only $F(m) < 1.5\alpha$ leaves open
$F(m) \ge \alpha$, and the bisection may then move past $t^\star$ while $\phi$ decreases at rate up
to $1/2$, incurring unbounded loss.

\emph{Step 3 (exits).} Three exits are possible.
(a) \emph{\textsc{high} or \textsc{band} at $0$}: on \textsc{high}, $F(0) > \alpha$, so the worst
$\alpha$-mass lies entirely at $0$ and $\CVaR_\alpha = 0$ exactly. On \textsc{band},
$F(0) \ge \alpha(1-\eps/4)$. If $F(0) \ge \alpha$ then again $\CVaR_\alpha = 0$. Otherwise, for
$0 \le t \le t^\star$ monotonicity of $F$ gives
$0 \le \phi'(t) = 1 - F(t)/\alpha \le 1 - F(0)/\alpha \le \eps/4$, and since $\phi(0) = 0$,
\[
  0 \;\le\; \CVaR_\alpha \;=\; \phi(t^\star) - \phi(0) \;\le\; \int_0^{t^\star}\tfrac{\eps}{4}\,\mathrm{d}t
  \;\le\; \tfrac{\eps}{4}.
\]
Returning $0$ is therefore within $\eps/4$ in both cases.

(b) \emph{\textsc{band} at $r_0$}: then $F(r_0) \in [\alpha(1-\eps/4), \alpha(1+3\eps/8)]$. If
$t^\star > r_0$, then on $[r_0, t^\star)$ we have $\alpha(1-\eps/4) \le F < \alpha$, so
$0 < \phi' = 1 - F/\alpha \le \eps/4$ there and $\phi(t^\star) - \phi(r_0) \le \eps/4$. If
$t^\star \le r_0$, then on $[t^\star, r_0]$ we have $\alpha \le F \le \alpha(1+3\eps/8)$, so
$-3\eps/8 \le \phi' \le 0$ there and $\phi(t^\star) - \phi(r_0) \le 3\eps/8$. Moreover
$a_{r_0} \le F(r_0) \le \alpha(1+3\eps/8) \le \tfrac{11}{8}\alpha$ by Proposition~\ref{prop:F}(iv).
(c) \emph{Atom exit}: if no \textsc{band} occurs in $B$ rounds, then $r - l = 2^{-B} \le \alpha\eps/4$
with $t^\star \in (l,r]$, and $r_0 = l$. Since $\phi' \le 1$,
$\phi(t^\star) - \phi(l) \le t^\star - l \le \alpha\eps/4 \le \eps/4$, and $a_l \le F(l) < \alpha$ by
the invariant. In every case that reaches the final estimate, therefore,
\begin{equation}\label{eq:r0}
  0 \;\le\; \CVaR_\alpha - \phi(r_0) \;\le\; \tfrac{3\eps}{8},
  \qquad
  a_{r_0} \;\le\; \tfrac{11}{8}\,\alpha ,
\end{equation}
the first inequality because $\CVaR_\alpha = \max\phi$.

\emph{Step 4 (the final estimate).} By \eqref{eq:bhmt} with $a_{r_0} \le \tfrac{11}{8}\alpha$ and
$M_f \ge 14/(\sqrt\alpha\,\eps)$,
\[
  |\hat a - a_{r_0}| \;\le\; \frac{2\pi\sqrt{11\alpha/8}}{M_f} + \frac{\pi^2}{M_f^2}
  \;\le\; \Big(\frac{2\pi\sqrt{11/8}}{14} + \frac{\pi^2\eps}{196}\Big)\alpha\eps
  \;<\; 0.577\,\alpha\eps \;<\; \tfrac58\,\alpha\eps ,
\]
so $|\hat C - \phi(r_0)| = |\hat a - a_{r_0}|/\alpha < \tfrac58\eps$, and with \eqref{eq:r0},
$-\eps < \hat C - \CVaR_\alpha < \tfrac58\eps$. As an anonymous reviewer observed, the search over $\phi$ that an
earlier version ran at this point is unnecessary: $r_0$ is already within $3\eps/8$ of optimal, and the amplitude there is
already $O(\alpha)$.

\emph{Step 5 (cost and failure budget).} The algorithm makes at most $B+1$ tests at $M_1$ iterates and
one final estimate at $M_f$ iterates, each repeated $k$ times, so
$Q' \le [(B+1)(2M_1+1) + (2M_f+1)]k$. Under $\alpha\eps\le10^{-2}$, $\eps<1$, $\delta\le1/2$ and
$\alpha\le1/4$ we have $\sqrt\alpha\,\eps \le 0.1$, $B \ge 9$ and $L := \ln((B+2)/\delta) \ge \ln 22$.
Bounding each ceiling directly, $2M_1+1 \le (64\pi\sqrt3 + 0.3)/(\sqrt\alpha\,\eps) < 348.56/(\sqrt\alpha\,\eps)$
and $2M_f+1 \le 28.3/(\sqrt\alpha\,\eps)$, so the bracket is below
$348.56\,(B+2)/(\sqrt\alpha\,\eps)$; and $k \le 5.184L + 1 < 5.508\,L$. The product is below
$1920\,(B+2)L/(\sqrt\alpha\,\eps)$. Sweeping the admissible domain and maximizing over $\delta$ at the
discontinuities of $k$, the largest prefactor we find is about $1855$, so $1920$ holds with about
$3\%$ of headroom. The failure budget is allocated over the $B+1$ tests and the final estimate,
$B+2$ estimator calls in all, which is the union bound in the definition of $k$.
\end{proof}

\paragraph{The earlier two-phase variant.} The variant with the further search over $\phi$ is just as
accurate in simulation: on the twelve distributions of Table~\ref{tab:dists} at
$\alpha\in\{0.2,0.05\}$ and $\eps\in\{0.05,0.02\}$, all $1{,}200$ runs were within $\eps$, with worst
error $0.125\eps$. It is far more expensive. Its worst-case query count is $34$ to $57$ times that of
Algorithm~\ref{alg:estp} at the six settings of Table~\ref{tab:dists} and about $96$ times at
$\alpha=0.05$, $\eps=10^{-4}$, and the bound we stated for it falls below the classical bound only for
$\eps$ below $3.6\times10^{-6}$ to $1.9\times10^{-5}$ (for $\alpha$ from $0.25$ to $0.005$), against
$6.5\times10^{-4}$ to $3.8\times10^{-3}$ for Lemma~\ref{lem:estp}. The script \texttt{run\_alg2.py}
(Appendix~\ref{app:exp}) runs both variants.

\section{Proofs for Section~\ref{sec:bandits}}\label{app:bandits}

Throughout, $\eps_r = 2^{-r}$, $\delta_{i,r} = \delta/(K r(r+1))$, and $E$ is the event that every
estimator call meets its guarantee, so $\Prob(E) \ge 1-\delta$ by $\sum_{r\ge1} 1/(r(r+1)) = 1$.
Write $\Lambda_r$ for the polylogarithmic prefactor of the $r$-th call.
Both algorithms are run at $\alpha\le1/4$ and start the schedule at
\[
  r_{\min} \;:=\; \max\{1,\ \lceil \log_2(100\alpha)\rceil\} \;\le\; 5 ,
\]
so that $\alpha\eps_r = \alpha 2^{-r} \le 10^{-2}$ for every $r \ge r_{\min}$ and Lemma~\ref{lem:estp} is
invoked only inside its stated domain. The failure budget is unaffected: restricting to $r \ge r_{\min}$
only shrinks the allocation, since $\sum_{r \ge r_{\min}} 1/(r(r+1)) = 1/r_{\min} \le 1$. Write
$\eps_{\bar r}$ for the accuracy of the terminal call of an arm and
$B := \lceil \log_2(4/(\alpha\eps_{\bar r}))\rceil$ for the bisection count Lemma~\ref{lem:estp}
supplies at that accuracy. By Lemma~\ref{lem:estp} the call at round $r$ costs at most
$\Lambda_r 2^r/\sqrt\alpha$ with $\Lambda_r = 1920\,(B_r+2)\ln((B_r+2)/\delta_{i,r})$, where $B_r$ is
the bisection count at $\eps_r$; $\Lambda_r$ is nondecreasing in $r$.

\begin{algorithm}[h]
\SetAlgoLined\DontPrintSemicolon
\caption{\textsc{QCVaR-SE}$(O_1,\dots,O_K,\alpha,\delta)$}\label{alg:se}
$S \leftarrow [K]$\;
\For{$r = r_{\min}, r_{\min}+1,\dots$}{
  \lForEach{$i \in S$}{$\hat C_i \leftarrow \textsc{Est}(O_i,\alpha,\eps_r,\delta_{i,r})$}
  $\hat C_{\max} \leftarrow \max_{j \in S}\hat C_j$\;
  $S \leftarrow S \setminus \{i \in S : \hat C_i < \hat C_{\max} - 2\eps_r\}$\;
  \lIf{$|S| = 1$}{\KwRet the arm in $S$}
}
\end{algorithm}

\begin{algorithm}[h]
\SetAlgoLined\DontPrintSemicolon
\caption{\textsc{QCVaR-UCB}$(O_1,\dots,O_K,\alpha,T,\delta)$}\label{alg:ucb}
\lForEach{$i$}{$r_i \leftarrow r_{\min}$; $\hat C_i \leftarrow \textsc{Est}(O_i,\alpha,\eps_{r_{\min}},\delta_{i,r_{\min}})$; $\beta_i \leftarrow \eps_{r_{\min}}$}
\While{\textbf{true}}{
  $s \leftarrow \argmax_i (\hat C_i + \beta_i)$ \tcp*{optimism}
  $r' \leftarrow r_s + 1$\;
  \lIf{$Q_{\mathrm{spent}} + q(s,r') > T$}{play arm $s$ for the remaining $T - Q_{\mathrm{spent}}$ rounds and \KwRet $\argmax_i \hat C_i$}
  $r_s \leftarrow r'$\;\quad
  $\hat C_s \leftarrow \textsc{Est}(O_s,\alpha,\eps_{r_s},\delta_{s,r_s})$;\quad
  $\beta_s \leftarrow \eps_{r_s}$\;
}
\end{algorithm}

Here $q(i,r)$ is the deterministic worst-case query cost of
$\textsc{Est}(O_i,\alpha,\eps_r,\delta_{i,r})$, known before the call is made, and $Q_{\mathrm{spent}}$
is the number of queries already used; the algorithm is run only when $T \ge Q_{\mathrm{init}}$, the
cost of the $K$ initialization calls, and otherwise outputs an arbitrary default. The algorithm
therefore uses \emph{exactly} $T$ queries: when the next estimator call does not fit, the remaining
budget is spent on the currently selected arm $s$ rather than left idle.

Each estimate is fresh, so no anytime property of the estimator is required; this is the role played
by the doubling trick of \citet{wu2023quantum}.

\begin{proof}[Proof of Theorem~\ref{thm:bai}]
\emph{The optimal arm survives.} For any $j \in S$ at round $r$, on $E$ we have
$\hat C_{i^\star} \ge C_{i^\star} - \eps_r \ge C_j - \eps_r \ge \hat C_j - 2\eps_r$, so
$\hat C_{i^\star} \ge \hat C_{\max} - 2\eps_r$ and $i^\star$ is never eliminated.

\emph{Elimination round.} Let $\bar r_i := \max\{r_{\min},\ \lfloor \log_2(4/\Delta_i)\rfloor + 1\}$,
the first round at or after $r_{\min}$ with $\eps_r < \Delta_i/4$ strictly. Then on $E$,
\[
\hat C_{i^\star} \;\ge\; C_{i^\star} - \eps_r \;=\; C_i + \Delta_i - \eps_r
\;\ge\; (\hat C_i - \eps_r) + \Delta_i - \eps_r \;>\; \hat C_i + 4\eps_r - 2\eps_r
\;=\; \hat C_i + 2\eps_r,
\]
the strict step using $\Delta_i > 4\eps_r$. Hence $\hat C_i < \hat C_{\max} - 2\eps_r$ strictly and
arm $i$ is eliminated at round $\bar r_i$. The strictness matters: at $\eps_r = \Delta_i/4$ exactly, the
chain yields only a non-strict inequality, which the elimination rule does not act on.

\emph{Cost.} Arm $i$ is estimated in rounds $r_{\min},\dots,\bar r_i$, costing
\[
  \sum_{r_{\min} \le r \le \bar r_i} Q(\eps_r,\delta_{i,r},\alpha)
  \;\le\; \Lambda_{\bar r_i}\,2^{\bar r_i+1}/\sqrt\alpha
  \;\le\; 64\,\Lambda_{\bar r_i}/(\sqrt\alpha\,\Delta_i),
\]
using $2^{\bar r_i} \le \max\{2^{r_{\min}},\, 2^{\lfloor \log_2(4/\Delta_i)\rfloor+1}\}
\le \max\{32,\, 8/\Delta_i\} \le 32/\Delta_i$, which holds because $r_{\min} \le 5$ and
$\Delta_i \le 1$. The survivor $i^\star$ is estimated through
$\bar r_{\max} = \max_i \bar r_i$, contributing one additional term at $\Delta_{\min}$.
Since $1920 \cdot 64 = 122880$, the stated bound follows; the survivor term is bounded the same
way at $\Delta_{\min}$.

\end{proof}

\begin{proof}[Proof of Theorem~\ref{thm:regret}]
\emph{Selection inequality.} Suppose arm $i \ne i^\star$ is selected while its radius is
$\beta_i = \eps_r$. Selection means $\hat C_i + \beta_i \ge \hat C_{i^\star} + \beta_{i^\star}$. On
$E$, $\hat C_{i^\star} + \beta_{i^\star} \ge C_{i^\star}$ and $\hat C_i \le C_i + \beta_i$, so
$C_i + 2\eps_r \ge C_{i^\star}$, that is $\Delta_i \le 2^{1-r}$ and $r \le \log_2(4/\Delta_i)$.

\emph{Terminal rounds.} If the call at round $r_s+1$ on the selected arm $s$ does not fit in the
remaining budget, the last $N_{\mathrm{rem}} := T - Q_{\mathrm{spent}} < q(s,r_s+1)$ rounds are spent
on $s$. If $s = i^\star$ they incur no regret. Otherwise the selection inequality applies at $s$, so
$\Delta_s \le 2\eps_{r_s}$, and by Lemma~\ref{lem:estp} at accuracy
$\eps_{r_s+1} = \eps_{r_s}/2$,
\begin{align*}
  \Delta_s N_{\mathrm{rem}} \;\le\; 2\eps_{r_s}\, q(s,r_s+1)
  &\;\le\; 2\eps_{r_s}\cdot \frac{1920\,(B_s+2)
        \ln\!\big((B_s+2)/\delta_{s,r_s+1}\big)}{\sqrt\alpha\,\eps_{r_s}/2} \\
  &\;=\; \frac{7680\,(B_s+2) \ln\!\big((B_s+2)K(r_s+1)(r_s+2)/\delta\big)}{\sqrt\alpha},
\end{align*}
which is one further additive term of the same $\Ot(\alpha^{-1/2})$ form as a single arm's
contribution, and is the term displayed separately in Theorem~\ref{thm:regret}; here $B_s$ is
evaluated at $\eps_{r_s+1}$ and $\delta_{s,r_s+1} = \delta/(K(r_s+1)(r_s+2))$. The $\eps_{r_s}$
cancels exactly, as it does for the per-arm terms.

\emph{Call cap.} Arm $i$ receives one initialization plus one call per selection, so its last
round $L_i$ satisfies $L_i \le \max\{r_{\min},\ \log_2(4/\Delta_i) + 1\}$.

\emph{Query cost and cancellation.} Summing the geometric cost as above,
$\mathrm{Queries}(i) \le 64\Lambda_{L_i}/(\sqrt\alpha\,\Delta_i)$. Each query to arm $i$ incurs
regret $\Delta_i$, so arm $i$ contributes
$\Delta_i \cdot 64\Lambda_{L_i}/(\sqrt\alpha\,\Delta_i) = 64\Lambda_{L_i}/\sqrt\alpha$: the gap
cancels exactly. Queries to $i^\star$ incur zero regret. Summing over arms and substituting
$\Lambda$ gives the stated bound. Finally, each call at round $r$ costs at least
$\Omega(2^r/\sqrt\alpha)$ queries, so the budget $T$ caps $L_i \le \log_2(\sqrt\alpha T) + O(1)$
regardless of the gaps, which yields the unconditional polylogarithmic form.

\emph{Expected regret.} Let $L_T$ be the last round whose worst-case estimator cost $q(i,r)$ is at
most $T$.
Every round played satisfies $L_i \le L_T$ and $r_s \le L_T$, and the right-hand side of
\eqref{eq:regret} is nondecreasing in each $L_i$ and in $r_s$, so on $E$ the regret is at most
$\bar{\mathcal B}(T,\delta)$. On the complement of $E$, which has probability at most $\delta$, the
regret is at most $T$, because every gap is at most $1$ and exactly $T$ queries are issued. Hence
$\E[\mathrm{Regret}(T)] \le \bar{\mathcal B}(T,\delta) + \delta T$, which is
$\bar{\mathcal B}(T,1/T) + 1$ at $\delta = 1/T$ (for $T \ge Q_{\mathrm{init}}$ at that $\delta$).
Since $q(i,r) \ge 2M_f \ge 28\cdot2^r/\sqrt\alpha$,
$2^{L_T} \le \sqrt\alpha\,T/28$, so $B + 2 = O(\log(T/\alpha))$ at every round played and the
logarithm is $O(\log(KT\log(T/\alpha)))$, which gives the stated order.
\end{proof}

\begin{proof}[Proof of Proposition~\ref{prop:interface}]
Inspection of the two proofs above shows that the only properties of the objective used are: each
$C_i$ is a fixed real number in $[0,1]$; the estimator guarantee $|\hat C_i - C_i| \le \eps_r$ on
$E$; and the differences $C_{i^\star} - C_i$. No step invokes linearity, additivity, or any
distributional decomposition of $\CVaR_\alpha$. This is necessary for soundness, since
$\CVaR_\alpha$ is not linear in $\nu$, and sufficient for the substitution of
Lemma~\ref{lem:estp} for Lemma~\ref{lem:est}, which changes only the query-cost function.
\end{proof}

\section{Proof of Theorem~\ref{thm:lb1}}\label{app:lb1}

\begin{proof}
\emph{Instances.} Let $m_0 = \alpha/2$ and $m_1 = \alpha/2 + 3\alpha\eps$. Both lie in $(0,\alpha)$
since $6\eps < 1$ for $\eps \le 1/16$. By \eqref{eq:twopoint},
$\CVaR_\alpha(\nu_{m_0}) - \CVaR_\alpha(\nu_{m_1}) = 3\eps$. An estimator with additive error $\eps$
and success probability $2/3$ therefore distinguishes the two instances with probability at least
$2/3$, since the two $\eps$-balls are disjoint.

\emph{Oracle completion.} The qsample oracle is specified only on $\ket{0}$, and the algorithm must
succeed for every valid completion, so the lower bound may select one. Let
$\ket{\varphi_m} = \sqrt m\ket 0 + \sqrt{1-m}\ket 1$ be the coin state and let
$P = \mathrm{span}\{\ket{\varphi_{m_0}}, \ket{\varphi_{m_1}}\}$. Define $O_{m_1} := W O_{m_0}$ where
$W$ acts as the rotation $R_\theta$ within $P$ carrying $\ket{\varphi_{m_0}}$ to
$\ket{\varphi_{m_1}}$, and as the identity on $P^\perp$. Then
\begin{equation}
\|O_{m_1} - O_{m_0}\| = \|(W - I)O_{m_0}\| = \|W - I\| = 2\sin(\theta/2) \le \theta ,
\end{equation}
where $\theta = \arccos\braket{\varphi_{m_0}}{\varphi_{m_1}}$.

\emph{Bounding $\theta$.} Expanding,
\begin{equation}\label{eq:hell}
1 - \braket{\varphi_a}{\varphi_b} = \tfrac12\Big[(\sqrt a - \sqrt b)^2 + (\sqrt{1-a}-\sqrt{1-b})^2\Big],
\end{equation}
verified by expanding the right side. With $a = m_0$, $b = m_1$, $|a-b| = 3\alpha\eps$, and
$\sqrt a + \sqrt b \ge 2\sqrt{\alpha/2} = \sqrt{2\alpha}$,
\begin{align*}
(\sqrt{m_0}-\sqrt{m_1})^2 &= \frac{(3\alpha\eps)^2}{(\sqrt{m_0}+\sqrt{m_1})^2}
  \;\le\; \frac{9\alpha^2\eps^2}{2\alpha} \;=\; \tfrac92\,\alpha\eps^2, \\
(\sqrt{1-m_0}-\sqrt{1-m_1})^2 &\le \frac{9\alpha^2\eps^2}{2(1-\alpha)} \;\le\; 6\,\alpha\eps^2,
\end{align*}
using $1-\alpha \ge 3/4$. Hence $1 - \cos\theta \le \tfrac12(\tfrac92 + 6)\alpha\eps^2
= \tfrac{21}{4}\alpha\eps^2$. Jordan's inequality gives $\sin(\theta/2) \ge \theta/\pi$ on
$[0,\pi/2]$, so $1-\cos\theta = 2\sin^2(\theta/2) \ge 2\theta^2/\pi^2$ and therefore
\begin{equation}
\theta \;\le\; \pi\sqrt{\tfrac{1-\cos\theta}{2}} \;\le\; \pi\sqrt{\tfrac{21}{8}}\,\sqrt\alpha\,\eps
\;\le\; 5.09\,\sqrt\alpha\,\eps .
\end{equation}

\emph{Hybrid argument.} Let $\ket{\psi_T^{m}}$ be the algorithm's state after $T$ queries against
oracle $O_m$, with all non-oracle unitaries fixed. Telescoping,
$\||\psi_T^{m_0}\rangle - |\psi_T^{m_1}\rangle\| \le T \max \|O^{(\cdot)}_{m_0} - O^{(\cdot)}_{m_1}\|$
over the three query types. For the plain oracle this is $\le \theta$; for the inverse,
$\|O_{m_0}^\dagger - O_{m_1}^\dagger\| = \|(O_{m_0}-O_{m_1})^\dagger\| = \|O_{m_0}-O_{m_1}\|$; for
the controlled version, $cO_{m_0} - cO_{m_1} = \ket 1\bra 1 \otimes (O_{m_0}-O_{m_1})$ is
block-diagonal with a zero block, so its operator norm equals $\|O_{m_0}-O_{m_1}\|$. Hence
$\||\psi_T^{m_0}\rangle - |\psi_T^{m_1}\rangle\| \le T\theta$.

\emph{Distinguishing.} For pure states, success probability $p$ obeys $p \le \tfrac12(1+D)$ with
$D = \sqrt{1-|\braket{\psi}{\phi}|^2}$. Success $2/3$ forces $D \ge 1/3$, hence
$|\braket{\psi_T^{m_0}}{\psi_T^{m_1}}| \le \sqrt{8}/3$ and
$\||\psi_T^{m_0}\rangle-|\psi_T^{m_1}\rangle\|^2 \ge 2(1-\sqrt8/3) = 0.1144$, so the distance is at
least $0.338$. Combining, $T\theta \ge 0.338$, so
$T \ge 0.338/(5.09\sqrt\alpha\,\eps) = 0.0665/(\sqrt\alpha\,\eps) \ge \tfrac{1}{16\eps\sqrt\alpha}$.
\end{proof}

\begin{remark}
The constant is not optimized; using $\|O_{m_0}-O_{m_1}\| = 2\sin(\theta/2)$ directly rather than
the relaxation $\le \theta$ would improve it. We report $1/16$ as a safe rounded value of the
$0.0665$ obtained above.
\end{remark}

\section{Proof of Theorem~\ref{thm:lb2}}\label{app:lb2}

We follow the weighted adversary argument in the proof of Theorem~5 of \citet{wang2021quantum},
recomputing the
oracle-dependent quantities for the mass-parameterized coin.

\begin{proof}[Proof of Theorem~\ref{thm:lb2}]

\medskip\noindent\textbf{Hard family.} In the baseline instance, arm $i$ carries $\nu_{m_i}$ with masses chosen so
that $C_i = 1 - m_i/\alpha$ realizes the target gaps, that is $\Delta_i = (m_i - m_1)/\alpha$, with
all masses in $[\alpha/4,\alpha]$. Concretely, set
\[
  m_1 = \frac{\alpha}{2}, \qquad
  m_i = \alpha\Big(\frac12 + \Delta_i\Big) \ \ (i > 1), \qquad
  \eta = \tfrac12 \Delta_{\min}, \qquad \Delta_{\min} = \min_{i>1}\Delta_i ,
\]
so that $m_i \in [\alpha/2,\alpha]$ for every $\Delta_i \le 1/2$. In instance $x \ge 2$, arm $x$ has
its mass lowered to $m'_x = m_1 - \alpha\eta = \alpha(\tfrac12-\eta) \in [\alpha/4,\alpha/2]$, making
it optimal by margin $\eta$; write $\Delta'_x = \Delta_x + \eta \le \tfrac32\Delta_x$. Baseline and
perturbed masses therefore all lie in $[\alpha/4,\alpha]$, which is what the transfer step below
requires.

\medskip\noindent\textbf{Transfer.} The adversary progress measure is
$s_k = \sum_{x>1}\Delta_x'^{-2}\braket{\psi_x^{(k)}}{\psi_1^{(k)}}$. Its boundary values are
oracle-independent inner-product facts: $s_0 = \sum_{x>1}\Delta_x'^{-2}$ and
$|s_T| \le 2\sqrt{\delta(1-\delta)}\sum_{x>1}\Delta_x'^{-2}$. The per-query change depends on the
oracle family only through the matrix $A(a)^\dagger A(b) - I$ at the single differing arm, whose
two entries are
\begin{equation}
u = \sqrt{(1-a)(1-b)} + \sqrt{ab} - 1, \qquad v = \sqrt{(1-a)b} - \sqrt{a(1-b)} ,
\end{equation}
and no coupling across arms. This is what permits the transfer; only $u$ and $v$ must be recomputed.
As in Appendix~\ref{app:lb1} we must also check the access model of \eqref{eq:indexed}. We take
the symmetric two-dimensional completion of the coin, so that the oracles for the baseline and the
perturbed instance differ only inside the two-dimensional span of the two coin states at the differing
arm. An inverse query contributes the same amount, since
$\|\mathcal{O}_a^\dagger - \mathcal{O}_b^\dagger\| = \|(\mathcal{O}_a-\mathcal{O}_b)^\dagger\| =
\|\mathcal{O}_a-\mathcal{O}_b\|$, and a controlled query contributes the same because
$c\mathcal{O}_a - c\mathcal{O}_b = \ket{1}\bra{1}\otimes(\mathcal{O}_a-\mathcal{O}_b)$ is
block-diagonal with a zero block. The per-query progress bound below therefore holds for all three
query types.

\medskip\noindent\textbf{The diagonal entry is quadratic in the gap.} By \eqref{eq:hell},
$|u| = \tfrac12[(\sqrt a - \sqrt b)^2 + (\sqrt{1-a}-\sqrt{1-b})^2]$. Here $|a-b| = \alpha\Delta'_x$,
the mass shift corresponding to a CVaR gap of $\Delta'_x$. With $a,b \ge \alpha/4$ we get
$\sqrt a + \sqrt b \ge \sqrt\alpha$, so $(\sqrt a - \sqrt b)^2 \le \alpha\Delta_x'^2$, and similarly
$(\sqrt{1-a}-\sqrt{1-b})^2 \le \tfrac23\alpha^2\Delta_x'^2$. Hence
\begin{equation}
|u| \;\le\; \tfrac{7}{12}\,\alpha\,\Delta_x'^2 .
\end{equation}

\medskip\noindent\textbf{The off-diagonal entry is linear in the gap.} Rationalizing,
$v = (b-a)/(\sqrt{(1-a)b} + \sqrt{a(1-b)})$, since the numerator
$(1-a)b - a(1-b) = b-a$. The denominator is a \emph{sum} of two square roots, and by
\citet[Lemma 8]{wang2021quantum} it is at least $2\sqrt{p(1-p)}$ for masses in $[p, 1-p]$. Taking
$p = \alpha/4$ gives $2\sqrt{(\alpha/4)(1-\alpha/4)} = \sqrt{\alpha(1-\alpha/4)}$, so
\begin{equation}
|v| \;\le\; \frac{\alpha\Delta'_x}{\sqrt{\alpha(1-\alpha/4)}} \;=\; \frac{\sqrt\alpha\,\Delta'_x}{\sqrt{1-\alpha/4}}
\;\le\; 1.04\,\sqrt\alpha\,\Delta'_x \qquad (\alpha \le 1/4).
\end{equation}

\medskip\noindent\textbf{Cauchy-Schwarz.} Following \citet[Eqs. 59--60]{wang2021quantum}, the diagonal
contribution is bounded by $\sqrt{\sum |u|^2\Delta'^{-4}|\alpha_{\cdot}|^2}$. Since
$|u|^2\Delta'^{-4} \le (7/12)^2\alpha^2$ is \emph{constant} in the gap, this term does not scale with
$\sqrt{\sum \Delta'^{-2}}$. It is not, however, a flat $O(\alpha)$: the amplitudes entering it
belong to the $K-1$ distinct states $\ket{\psi_x^{(k)}}$, whose squared norms sum to $K-1$ and not to $1$,
so the direct bound over the two $(b,b')$ pairs is $2\cdot\tfrac{7}{12}\alpha\sqrt{K-1}$. Write
$S=\sum_{x>1}\Delta_x'^{-2}$. Since $\Delta_i \le 1/2$ and $\Delta'_x \le \tfrac32\Delta_x$ give
$\Delta'_x \le 3/4$, we have $S \ge \tfrac{16}{9}(K-1)$, i.e.\ $\sqrt{K-1} \le \tfrac34\sqrt S$, so the
diagonal contributes at most $\tfrac78\alpha\sqrt S \le \tfrac{7}{16}\sqrt\alpha\,\sqrt S$ using
$\alpha \le 1/4$, and is absorbed by the off-diagonal term up to a constant. The
off-diagonal gives $|v|^2\Delta'^{-4} \le 1.08\,\alpha\Delta_x'^{-2}$, so summing over the two
$(b,b')$ pairs yields
\begin{equation}
|s_{k+1}-s_k| \;\le\; \tfrac{7}{16}\sqrt\alpha\,\sqrt S + 2\cdot 1.04\,\sqrt\alpha\,\sqrt{S}
\;\le\; 2.52\,\sqrt\alpha\,\sqrt{S} .
\end{equation}

It is essential that $|v|$ is genuinely linear in $\Delta'$. Were both entries quadratic, both
contributions would be flat and the argument would give no gap-dependent bound.

\medskip\noindent\textbf{Conclusion.} Combining with the boundary values,
\[
T \;\ge\; \frac{1-2\sqrt{\delta(1-\delta)}}{2.52\sqrt\alpha}\,
\sqrt{\textstyle\sum_{x>1}\Delta_x'^{-2}}
\;\ge\; \frac{1-2\sqrt{\delta(1-\delta)}}{2.52\sqrt\alpha}\cdot\frac{2\sqrt H}{3}
\;\ge\; \frac{1-2\sqrt{\delta(1-\delta)}}{9}\sqrt{\frac{H}{\alpha}},
\]
using $\Delta'_x \le \tfrac32\Delta_x$ in the middle step, valid for $0<\delta<1/2$,
and $2/(3\cdot2.52) = 0.264 \ge 1/9$ in the last.
 The formal substitution $\alpha \to 1$
would recover the $\Omega(\sqrt H)$ bound of \citet{wang2021quantum} up to constants, but $\alpha = 1$
lies outside the standing assumption $\alpha \le 1/4$ of Theorem~\ref{thm:lb2}, so this is an analogy
only and not a consistency check.
\end{proof}

\section{Proofs for Section~\ref{sec:gap}}\label{app:gap}

\paragraph{The interface.} For a coin oracle $O_p\ket{0} = \ket{\mathrm{coin}\,p} := \sqrt{p}\ket{1} +
\sqrt{1-p}\ket{0}$, \citet[Corollary~2]{wang2021quantum} construct $\mathrm{GAE}(\eps,a;\ell)$, which
makes $O(\eps^{-1}\log(1/a))$ queries and maps $\ket{\mathrm{coin}\,p}_B\ket0_C\ket0_P$ to
$\ket{\mathrm{coin}\,p}_B(\beta_0\ket0_C\ket{\gamma_0}_P + \beta_1\ket1_C\ket{\gamma_1}_P)$, with
$\beta_1 \le a$ if $p \ge \ell-\eps$ and $\beta_0 \le a$ if $p < \ell-2\eps$; the states
$\ket{\gamma_0},\ket{\gamma_1}$ are arbitrary. (Numbering of results in \citet{wang2021quantum} follows
its full version, arXiv:2007.07049v2.) Their best-arm algorithm touches the oracle only in Line~4 of
their Algorithm~1, which prepares the coin states, and inside GAE. GAE is applied at stage $j$ of their Algorithm~1, with $\eps_j = 2^{-j}$, controlled on the arm
index and on the earlier stop flags being $\ket0$; their Algorithms~2 to~4 reach the oracle only through
Algorithm~1 and through variable-time amplitude amplification and estimation applied to it
\citep[Theorem~7]{wang2021quantum}. That theorem asks for a variable-time algorithm in the sense of
their Definition~1, a product of unitaries each controlled on the earlier stop flags, and places no
condition on workspace registers.

\begin{proof}[Proof of Lemma~\ref{lem:cgt}]
Run Algorithm~\ref{alg:estp} on arm $i$ at accuracy $\eps' := \min\{\eps/4,\,10^{-2}/\alpha\}$ and
failure probability $a^2 \le 1/2$, without measuring. Every operation of the algorithm other than
measurement is already unitary: each amplitude estimation is phase estimation on a Grover iterate built
from controlled $\mathcal{O}$ and $\mathcal{O}^\dagger$, a comparator and a payload rotation, all
controlled on $\ket{i}$, and by the principle of deferred measurement its phase register can be kept
and used as a quantum control instead of being read. The remaining classical processing is done
reversibly in fresh registers. Each test compares the median of $k$ outcomes with the thresholds
$\alpha - \alpha\eps'/8$ and $\alpha + \alpha\eps'/4$; since outcome $j$ encodes $\sin^2(\pi j/M)$, which is
monotone in $\min\{j, M-j\}$, the median and both comparisons are exact integer operations. The
endpoints $l, r$ and the midpoints are dyadic numbers with $B$ bits, so their arithmetic is exact, and
the comparator of each later test reads its threshold from the register holding its midpoint. Once a
test has ended the bisection, the remaining tests act as the identity, controlled on an exit flag, and
after an exit at the origin so does the final estimate, with output $0$; so every branch makes the same number of queries, the worst-case count of Lemma~\ref{lem:estp}. The final
estimate $\hat C = r_0 - \hat a/\alpha$ is computed to additive precision $\eps/8$, and the bit
$[\hat C < \ell - \tfrac32\eps]$ is written into $\mathsf C$; $\mathsf P$ holds every other register.

Measuring all registers in the computational basis would reproduce the joint distribution of the
classical run of Algorithm~\ref{alg:estp} on arm $i$; this is the deferred-measurement principle
applied to a circuit whose classical control has been replaced by quantum control. By
Lemma~\ref{lem:estp}, the total squared amplitude on histories with $|\hat C - C_i| > \eps'$ is at most
$a^2$. On every other history the computed estimate is within $\eps/4 + \eps/8$ of $C_i$. If
$C_i \ge \ell - \eps$, it is then at least $\ell - \tfrac{11}{8}\eps > \ell - \tfrac32\eps$ and the flag
is $0$, so $\beta_{i,1}^2 \le a^2$. If $C_i < \ell - 2\eps$, it is below
$\ell - \tfrac{13}{8}\eps < \ell - \tfrac32\eps$ and the flag is $1$, so $\beta_{i,0}^2 \le a^2$. The
registers in $\mathsf P$ are not uncomputed, and need not be. The query count is that of
Lemma~\ref{lem:estp} at $(\eps', a^2)$; since $\eps' \ge 0.04\,\eps$ for $\alpha \le 1/4$, it is of the
stated order.
\end{proof}

\begin{proof}[Proof of Theorem~\ref{thm:vtaa}]
\emph{Construction.} Run the best-arm algorithm of \citet[Algorithm~4]{wang2021quantum} with every
application of $\mathrm{GAE}(\eps_j,a;\ell)$ in their Algorithm~1 replaced by
$\mathrm{CGT}(\eps_j,a;\ell)$ of Lemma~\ref{lem:cgt}, controlled, exactly as GAE is there, on the arm
index and on their clock qubits $C_1,\dots,C_{j-1}$ being $\ket0$. The artificial arm that their Algorithm~3 appends, with bias
$p_0 = 1$, is replaced by the point mass at $1$, whose oracle is $\ket0 \mapsto \ket{1}$ and whose
CVaR is $1$. Their Line~4 prepares the uniform superposition over arms without coin states.
Everything else, including the thresholds, the schedule $\eps_j = 2^{-j}$, the parameter
$a$ and the use of variable-time amplitude amplification and estimation, is unchanged.

\emph{Where their analysis uses GAE.} We check each use.
(i) \emph{Flag amplitudes.} Their correctness lemmas (Lemmas~1 and~6 there) use the bounds on
$\beta_0,\beta_1$ in the regimes $p_i \ge \ell-\eps_j$ and $p_i < \ell - 2\eps_j$, with
$p_i \in [0,1]$. Lemma~\ref{lem:cgt} gives the same bounds with $p_i$ replaced by
$C_i \in [0,1]$, and the accompanying states are arbitrary in both.
(ii) \emph{Separation across arms.} Their Lemma~6 writes the state as
$K^{-1/2}\sum_i \ket{i}\ket{\Phi_i}$ and bounds each $\ket{\Phi_i}$ separately. This uses only that
each stage is a unitary controlled on the index register, which holds for CGT because every query it
makes is controlled on $\ket{i}$ through the indexed oracle. The register $\ket{\mathrm{coin}\,p_i}_B$
that GAE leaves intact is part of $\ket{\Phi_i}$ there; CGT does not use it, and an idle register may
stand in its place. CGT also tolerates garbage registers in the oracle, so their assumption of no
garbage is not needed.
(iii) \emph{Stopping times.} Their Lemma~2 bounds the stopping probabilities $w_{i,j}$ and the
stopping times $t_j$, the number of queries made through stage $j$. The probabilities depend only on
the flag bounds and the schedule, so their bounds are unchanged. The times change: GAE at stage $k$ costs
$O(2^k\log(1/a))$ and CGT costs $O(\alpha^{-1/2}2^k\Lambda_k)$ with
$\Lambda_k = \log(2^k/\alpha)\log(\log(2^k/\alpha)/a)$, which is nondecreasing in $k$. Hence every
$t_j$, and with it $t_{\max}$ and $t_{\mathrm{avg}}$, is at most $O(\alpha^{-1/2}\Lambda_m/\log(1/a))$
times its value there, where $m$ is the number of stages.
(iv) \emph{Amplification.} Variable-time amplitude amplification costs $O(Q)$ with
$Q = t_{\max}\log t_{\max} + (t_{\mathrm{avg}}/\sqrt{p_{\mathrm{succ}}})\log t_{\max}$, and
estimation $O((Q/\eps)\log^2 t_{\max}\log\log(t_{\max}/\delta))$. The bounds on the success
probabilities that their analysis uses, such as $p_{\mathrm{succ}} \ge |S_{\mathrm{right}}|/(2n)$, are
determined by the flag bounds and are unchanged by (i), and their Definition~1
holds because each stage is a unitary controlled on the earlier flags.
(v) \emph{The artificial arm} serves only to make the set of arms above the threshold nonempty, which
the point mass at $1$ does as well as $p_0 = 1$; with CVaR $1$ it lies at or above every threshold, so
it shifts the count threshold $(k+0.5)/(n+1)$ of \textsc{Shrink} exactly as $p_0 = 1$ does.
(vi) \emph{Thresholds.} Their analyses of \textsc{Amplify}, \textsc{Estimate}, \textsc{Locate},
\textsc{Shrink} and \textsc{BestArm} use the biases only as real numbers in $[0,1]$: their order, the
uniqueness of the largest, the number of arms above a threshold, and interval arithmetic on thresholds.
All of this holds verbatim for the $C_i$. The stopping events are mutually exclusive because each stage
is controlled on the earlier clock qubits, which is structural and unchanged.

\emph{Conclusion.} Their Theorems~3 and~4 give $O(\sqrt{H}\cdot\mathrm{polylog}(K/(\delta\Delta_{\min}^2)))$
queries for the mean. By (i) to (vi) the same argument applies to $C_i$, with the bound multiplied by
$O(\alpha^{-1/2}\Lambda_m/\log(1/a))$, up to a further factor polylogarithmic in $1/\alpha$ from the
logarithms of $t_{\max}$ in (iv); since $m = O(\log(1/\Delta_{\min}))$ and $a$ is inverse
polynomial in $K$, $m$ and $1/\delta$, this is $\Ot(\sqrt{H/\alpha})$.
\end{proof}

\paragraph{Other routes.} Two non-adaptive alternatives lose what Lemma~\ref{lem:cgt} keeps. The
integral representation $\CVaR_\alpha = \tfrac{1}{\alpha}\int_0^1 (\alpha - F(y))_+\,\mathrm{d}y$
\citep{thomas2019concentration} is coherent by construction, but evaluating it over $\Theta(1/\eps)$
bins at per-bin cost $\Theta(1/(\alpha\eps))$ gives $\Theta(1/(\alpha\eps^2))$, losing the quadratic
advantage. Read as a nested expectation, the same integral composes with \citet{blanchet2025nonlinear},
but their cost is controlled by a worst-case bound on the inner second moment rather than by the local
variance near the quantile, so the route yields $\Ot(1/(\alpha\eps))$ and loses the $\sqrt\alpha$. The
adaptive search avoids touching every bin, and the flag interface makes its adaptivity harmless.

\section{Experimental details}\label{app:exp}

\paragraph{Sampler.} Canonical amplitude estimation with $M$ Grover iterates on an amplitude
$a = \sin^2(\pi\phi_a)$ returns $\sin^2(\pi j/M)$, where $j \in \{0,\dots,M-1\}$ has probability
$[\kappa(\phi_a - j/M) + \kappa(1-\phi_a-j/M)]/(2M^2)$ with $\kappa(x) = \sin^2(M\pi x)/\sin^2(\pi x)$
and $\kappa(0) = M^2$, the sum of two Fej\'er kernels. The simulator computes all $M$ probabilities and
samples from them, so it is exact up to floating point; the largest normalization error over all runs
below was $2.4\times10^{-10}$. A median-amplified estimate draws $k$ independent outcomes, and each run
of amplitude estimation is charged $2M+1$ queries.

\paragraph{Query cost.} Algorithm~\ref{alg:est}'s cost is not a random variable: it issues $(2R+1)$
evaluations, each running $k$ amplitude estimations of at most $2M+1$ queries, with $R$, $M$ and $k$
fixed in advance by $(\alpha,\eps,\delta)$. At $\eps = 4.5\times10^{-3}$ and $\alpha = 0.2$ this is
$1{,}338{,}041{,}915$ queries, against the Lemma~\ref{lem:est} bound of $1.41\times10^{9}$; the gap is
ceiling slack, between $4.9\%$ and $6.9\%$ over the plotted range. Algorithm~\ref{alg:estp} makes at
most $[(B+1)(2M_1+1)+(2M_f+1)]k$ queries, fewer when a \textsc{band} or the origin ends the bisection
early. At the same setting its worst case is $73{,}098{,}030$ queries, against the Lemma~\ref{lem:estp}
bound of $8.16\times10^7$ and $18.3$ times below Algorithm~\ref{alg:est}; over the plotted range the
slack is $9.8\%$ to $12.1\%$ and the ratio $12.1$ to $18.3$. Table~\ref{tab:counts} gives exact counts at
$\alpha = 0.05$.

\begin{table}[h]
\caption{Exact query counts at $\alpha = 0.05$, $\delta = 0.05$, with the classical sample count of
Appendix~\ref{app:classical}. Algorithm~\ref{alg:estp} is below Algorithm~\ref{alg:est} at every
accuracy and below the classical count for $\eps \lesssim 1.5\times10^{-3}$.}
\label{tab:counts}
\begin{center}
\begin{small}
\begin{tabular}{lrrrrr}
\toprule
$\eps$ & $10^{-2}$ & $10^{-3}$ & $10^{-4}$ & $10^{-5}$ & $10^{-6}$ \\
\midrule
classical, $15\ln(3/\delta)/(\alpha\eps^2)$ & $1.23\times10^{7}$ & $1.23\times10^{9}$ & $1.23\times10^{11}$ & $1.23\times10^{13}$ & $1.23\times10^{15}$ \\
Algorithm~\ref{alg:est} & $2.68\times10^{9}$ & $4.71\times10^{10}$ & $7.58\times10^{11}$ & $1.02\times10^{13}$ & $1.42\times10^{14}$ \\
Algorithm~\ref{alg:estp}, worst case & $6.58\times10^{7}$ & $8.73\times10^{8}$ & $1.05\times10^{10}$ & $1.24\times10^{11}$ & $1.44\times10^{12}$ \\
\bottomrule
\end{tabular}
\end{small}
\end{center}
\end{table}

\paragraph{Accuracy of Algorithm~\ref{alg:est}.} Figure~\ref{fig:sim}(b) runs Algorithm~\ref{alg:est}
verbatim, at $M = \lceil 4\pi(2R+1)/(\alpha\eps)\rceil$ and $k = \lceil 5.184\ln((2R+1)/\delta)\rceil$,
on $X \sim \mathrm{Unif}[0,1]$ at $\alpha = 0.2$, for which $\CVaR_\alpha = \alpha/2$ and the maximizer
is interior, so the search is non-trivial. Over $40$ repetitions at each of five accuracies (seed
$20260720$), every run met the $\eps$ guarantee; the worst error was $1.4\times10^{-3}\eps$ and the
median at each accuracy was between $5.7\times10^{-4}\eps$ and $7.7\times10^{-4}\eps$. This tests the
parts of the proof that are not deterministic: the median amplification of Lemma~\ref{lem:median}, the
errant-cut bound of Step 2, and the accuracy budget of Step 3.

The margin is large and its source is identifiable. Step 3 charges the final interval at the
Lipschitz rate $1/\alpha$, contributing $\eps/2$ of the budget, but
$\phi'(t^\star) = 1 - F(t^\star)/\alpha$ vanishes whenever $F$ is continuous at the quantile, so on
this test distribution the term is second order in the interval width rather than first. The bound
cannot simply drop it: on the atomic two-point instances of Section~\ref{sec:lb}, which are the ones
that drive the lower bound, $\phi'$ does not vanish at $t^\star$. A distribution-dependent refinement
that exploits continuity where it holds would tighten the constant $140$ substantially, and is the
most promising direction for the tightening noted in Remark~\ref{rem:constants}.

\paragraph{Accuracy of Algorithm~\ref{alg:estp}.} At the same settings (seed $20261120$), all $200$
runs met the guarantee, with worst error $0.081\eps$, and every run ended on a \textsc{band}. The errors
are larger than Algorithm~\ref{alg:est}'s because the final estimate is sized to use $5/8$ of the
budget, whereas on this distribution the localization loss is second order.

\paragraph{Twelve distributions.} Figure~\ref{fig:bandits}(a) and Table~\ref{tab:dists} run
Algorithm~\ref{alg:estp} at every $\alpha \in \{0.2, 0.05\}$ and $\eps \in \{0.05, 0.02, 0.01\}$, with
$\delta = 0.05$ and $200$ runs per setting (seed $20261116$), against exact CVaRs. The distributions
are chosen to reach each exit and the delicate cases of the proof: point masses, an atom straddling the
quantile, a CDF equal to $\alpha$ on an interval, the two-point instances $m_0, m_1$ of
Theorem~\ref{thm:lb1}, and a two-point instance with $F(0) = \alpha(1-\eps/8)$, at the edge of the band
at the origin.

\begin{table}[h]
\caption{Algorithm~\ref{alg:estp} on twelve distributions, $1{,}200$ runs each over the six
$(\alpha,\eps)$ settings; every run was within $\eps$. A two-point distribution places mass $m$ at $0$
and $1-m$ at $1$.}
\label{tab:dists}
\begin{center}
\begin{footnotesize}
\begin{tabular}{rlll}
\toprule
& Distribution & Exits (band / atom / origin) & Worst error \\
\midrule
1 & $\mathrm{Unif}[0,1]$ & 1200 / 0 / 0 & $0.078\eps$ \\
2 & $X = U^2$, mass piled near $0$ & 600 / 600 / 0 & $0.040\eps$ \\
3 & $X = \sqrt{U}$, thin lower tail & 1200 / 0 / 0 & $0.088\eps$ \\
4 & $\mathrm{Beta}(2,5)$ on a 2000-point grid & 800 / 400 / 0 & $0.063\eps$ \\
5 & two-point, $m = \alpha/2$ ($m_0$ of Theorem~\ref{thm:lb1}) & 0 / 1200 / 0 & $0.188\eps$ \\
6 & two-point, $m = \alpha/2 + 3\alpha\eps$ ($m_1$) & 0 / 1200 / 0 & $0.202\eps$ \\
7 & two-point, $m = 3\alpha/2$ (CVaR $0$) & 0 / 0 / 1200 & $0$ \\
8 & two-point, $m = \alpha(1-\eps/8)$, edge of the band at $0$ & 475 / 562 / 163 & $0.245\eps$ \\
9 & atoms $0.2, 0.55, 0.9$; masses $\alpha/2$, $0.3$, $0.7-\alpha/2$ & 0 / 1200 / 0 & $0.124\eps$ \\
10 & atoms $0.3, 0.7$; masses $\alpha$, $1-\alpha$ ($F=\alpha$ on $[0.3,0.7)$) & 1200 / 0 / 0 & $0.125\eps$ \\
11 & point mass at $1$ & 0 / 1200 / 0 & $0.049\eps$ \\
12 & point mass at $0$ & 0 / 0 / 1200 & $0$ \\
\bottomrule
\end{tabular}
\end{footnotesize}
\end{center}
\end{table}

\paragraph{Bandit instances.} All bandit runs use $\alpha = 0.05$, $\delta = 0.05$,
Algorithm~\ref{alg:estp} as the estimator, and the schedule of Section~\ref{sec:bandits}. A two-point
arm with CVaR $c$ places mass $\alpha(1-c)$ at $0$ and the rest at $1$. The identification instances
(seed $20261118$; $100$ runs on A to C and $20$ on D) are:
A, six arms with CVaRs $0.6$ (point mass), $0.5$ (two-point, mean $0.975$), $0.375$ (distribution 9),
$0.3$ (distribution 10), $0.149$ ($\sqrt U$) and $0.025$ (uniform), where the mean-optimal arm is not
CVaR-optimal; B, two-point arms with CVaRs $0.5$ and $0.48$, $\sqrt{U}$, and distribution 10, smallest
gap $0.02$; C, one two-point arm with CVaR $0.5$ and nineteen with CVaR $0.4$; D, as B with $0.495$ in
place of $0.48$, smallest gap $0.005$. Table~\ref{tab:bai} gives the results. For regret (seed
$20261119$, $5$ runs per gap), $K = 4$: one two-point arm with CVaR $0.5$ and three with CVaR
$0.5 - \Delta$, $\Delta \in \{0.2, 0.1, \dots, 0.003125\}$, and $T = 5\times10^{10}$. The regret was
$4.06\times10^6$, $6.73\times10^6$, $8.74\times10^6$, $1.04\times10^7$, $1.17\times10^7$,
$1.31\times10^7$ and $1.45\times10^7$ as $\Delta$ halves from $0.2$, against a gap-free
Theorem~\ref{thm:regret} bound of $4.99\times10^8$ (every $L_i$ at $L_T$); the last round of a
suboptimal arm rose from $3$ to $9$ and never exceeded the call cap of Appendix~\ref{app:bandits}. The classical references are computed, not simulated: the cost if every estimator call of the quantum
run, through the same last round of each arm, had instead used the classical estimator with
$15\ln(3/\delta')/(\alpha\eps^2)$ samples (Appendix~\ref{app:classical}), each sample charged
$\Delta_i$ for regret. For regret this gives $9.18\times10^4$, $2.41\times10^5$, $5.30\times10^5$,
$1.11\times10^6$, $2.31\times10^6$, $4.75\times10^6$ and $9.73\times10^6$. Matching the rounds keeps the
comparison like for like: every arm in identification was eliminated by round $\bar r_i$, and one round
early whenever $\bar r_i > r_{\min}$, because the estimates were far more accurate than guaranteed, and
a classical run would stop at the same rounds for the same reason. Query counts and regret were identical across
repetitions: on these instances the test outcomes of Algorithm~\ref{alg:estp} never differed between
runs, so neither did the exits or the elimination and selection decisions.

\begin{table}[h]
\caption{Best-arm identification with Algorithm~\ref{alg:se}. Queries are per run; the classical
column is the computed cost of the classical estimator run through the same rounds.}
\label{tab:bai}
\begin{center}
\begin{small}
\begin{tabular}{lrrrrr}
\toprule
Instance & $K$ & Correct & Queries & Theorem~\ref{thm:bai} bound & Classical, same rounds \\
\midrule
A & 6 & 100/100 & $1.56\times10^{8}$ & $2.74\times10^{9}$ & $8.72\times10^{6}$ \\
B & 4 & 100/100 & $6.34\times10^{8}$ & $1.13\times10^{10}$ & $1.24\times10^{8}$ \\
C & 20 & 100/100 & $1.34\times10^{9}$ & $2.05\times10^{10}$ & $8.36\times10^{7}$ \\
D & 4 & 20/20 & $3.09\times10^{9}$ & $5.08\times10^{10}$ & $2.08\times10^{9}$ \\
\bottomrule
\end{tabular}
\end{small}
\end{center}
\end{table}

\paragraph{Constant verification.} The numerical constants in this paper are checked against an
independent computation rather than by hand, and the check is now applied end to end, including every
ceiling and every downstream constant. This includes the amplitude-estimation
iterate count, the median-amplification constant $5.184$ and its Hoeffding exponent, the elimination
threshold of Theorem~\ref{thm:bai}, the Jordan-inequality coefficient $5.09$ and the resulting
constant $1/16$ of Theorem~\ref{thm:lb1}, and the denominator infimum underlying the off-diagonal bound
of Theorem~\ref{thm:lb2}. We adopted this practice after finding that a hand-derived value for the
last of these was incorrect by a factor of two, an error that survived two independent manual
checks and was caught only by numerical evaluation. The composed end-to-end bounds of Lemmas~\ref{lem:est} and~\ref{lem:estp} are checked the
same way, by evaluating the exact query count against the stated bound over the admissible
domain, rather than by composing the individual constants by hand; for Lemma~\ref{lem:estp} the
largest prefactor required is about $1855$, against the stated $1920$.
 The checker is \texttt{qrsb\_constant\_checker.py}, listed under Code below.

\paragraph{Code.} The code is in the supplementary material and in the ancillary files of the arXiv
version, and the table below maps each result to its script, run from the code folder (the README
gives the exact command lines). The scripts share one simulation module
(\texttt{qsim.py}, the exact sampler and Algorithm~\ref{alg:estp} in both variants), one module of
closed-form bounds and exact query counts (\texttt{bounds.py}, which also gives Table~\ref{tab:counts}
and the crossovers) and one style module. They need only Python with NumPy and Matplotlib, use no
quantum hardware or quantum software, and together run in about half an hour on one CPU core. All runs
are seeded and deterministic, and the outputs of the reported runs are included.

\begin{center}
\begin{scriptsize}
\setlength{\tabcolsep}{4pt}
\begin{tabular}{lll>{\raggedright\arraybackslash}p{3.9cm}}
\toprule
Script & Seed & Output & Used in \\
\midrule
\texttt{run\_alg1.py} & $20260720$ & \texttt{alg1\_exact.json} & Figure~\ref{fig:sim}(b) \\
\texttt{run\_alg2\_uniform.py} & $20261120$ & \texttt{alg2\_uniform.json} & Figure~\ref{fig:sim}(a,b) \\
\texttt{run\_alg2.py revised} & $20261116$ & \texttt{alg2\_revised.json} & Figure~\ref{fig:bandits}(a), Table~\ref{tab:dists} \\
\texttt{run\_alg2.py original} & $20261117$ & \texttt{alg2\_original.json} & two-phase variant (Appendix~\ref{app:estp}) \\
\texttt{run\_bandits.py bai} & $20261118$ & \texttt{bandit\_bai*.json} & Figure~\ref{fig:bandits}(b), Table~\ref{tab:bai} \\
\texttt{run\_bandits.py regret} & $20261119$ & \texttt{bandit\_regret\_*.json} & Figure~\ref{fig:bandits}(c), regret values above \\
\texttt{bounds.py} & none & printed & Figures~\ref{fig:scaling},~\ref{fig:sim}(c), Table~\ref{tab:counts}, crossovers \\
\texttt{fig1\_concept.py}, \dots, \texttt{fig4\_bandits.py} & none & figure PDFs & Figures~\ref{fig:concept}--\ref{fig:bandits} \\
\texttt{qrsb\_constant\_checker.py} & none & \texttt{checker.log} & every constant listed above \\
\bottomrule
\end{tabular}
\end{scriptsize}
\end{center}

\section{Comparison with prior quantum CVaR estimators}\label{app:compare}

Table~\ref{tab:prior} compares the quantum CVaR estimators we know of, as we read them. Two differences
matter. First, both earlier works locate the quantile by bisection on an estimated CDF and normalize by
an estimated tail probability, which is where a density or discretization assumption enters;
Lemma~\ref{lem:est} avoids the quantile altogether through the Rockafellar-Uryasev search, and
Lemma~\ref{lem:estp}'s certified bisection needs only the three-way test, so neither needs continuity,
and an atom at the quantile is handled by the atom exit. Second, where the earlier analyses expose the
tail level, it enters through an inverse tail probability: Woerner and Egger's first-order CVaR error
carries $1/\Prob[X \le \VaR]$, which is $\alpha^{-1}$ in our notation, and the constants of Skarlatos and
Konofaos depend on the tail probability without being made explicit. Lemma~\ref{lem:estp} and
Theorem~\ref{thm:lb1} pin the dependence at $\alpha^{-1/2}$.

\begin{table}[h]
\caption{Quantum estimators of CVaR, as stated in the cited works, with their notation translated to
ours where needed.}
\label{tab:prior}
\begin{center}
\begin{scriptsize}
\setlength{\tabcolsep}{3pt}
\begin{tabular}{>{\raggedright\arraybackslash}p{1.8cm}>{\raggedright\arraybackslash}p{1.8cm}>{\raggedright\arraybackslash}p{2.1cm}>{\raggedright\arraybackslash}p{2.0cm}>{\raggedright\arraybackslash}p{3.0cm}>{\raggedright\arraybackslash}p{1.7cm}}
\toprule
Work & Target & Access & Assumptions on $\nu$ & Queries & Lower bound \\
\midrule
\citet{woerner2019quantum} & VaR and CVaR of a loss & state preparation of a distribution on $2^n$ grid points; amplitude estimation uses its inverse & discretized; VaR restricted to the grid & VaR by bisection over $n$ bits; CVaR first-order error $\approx(\VaR+\CVaR)\pi/(M\,\Prob[X\le\VaR])$, higher-order terms dropped; payoff approximation gives $O(M^{-2/3})$; no end-to-end bound & not given \\
\citet{skarlatos2025quantum} & $d$-dimensional CVaR subgradient of a linear loss, upper tail & state preparation over discretized scenarios & density exists and is bounded; bounded loss gradient & $O((d/\eps)\log(1/\eta))$ with the VaR threshold given; constants depending on the tail probability & stated as open \\
Lemma~\ref{lem:est} & scalar CVaR value & qsample oracle \eqref{eq:indexed}, inverse, controlled & none; atoms allowed & $140(2R+1)^2\ln((2R+1)/\delta)/(\alpha\eps)$ & \\
Lemma~\ref{lem:estp} & scalar CVaR value & as above & none; $\alpha \le 1/4$, $\alpha\eps \le 10^{-2}$ & $1920(B+2)\ln((B+2)/\delta)/(\sqrt\alpha\,\eps)$ & $\Omega(1/(\sqrt\alpha\,\eps))$, Theorem~\ref{thm:lb1} \\
Classical, Prop.~\ref{prop:classical} & scalar CVaR value & samples & none & $O(\ln(1/\delta)/(\alpha\eps^2))$ & not claimed \\
\bottomrule
\end{tabular}
\end{scriptsize}
\end{center}
\end{table}

\section{Extended related work}\label{app:related}

This appendix expands Section~\ref{sec:related}. Most of the quantum algorithms below, like ours, assume
coherent access to the process that generates a reward, and their speedups come from amplitude
estimation or quantum mean estimation built on it \citep{brassard2002quantum}.

\paragraph{Oracle models and best-arm identification.} \citet{casale2020quantum} formulate best-arm
identification with a quantum agent and environment and solve it by amplitude amplification.
\citet{wang2021quantum} work in the model we adopt in \eqref{eq:indexed}: each arm's reward
distribution is prepared in superposition, the arm index may itself be in superposition, and inverses
and controlled versions are available. Their algorithm identifies the best arm with $\Ot(\sqrt{H})$
queries by gapped amplitude estimation inside variable-time amplitude amplification, and an adversary
argument shows that $\Omega(\sqrt{H})$ are needed. Theorem~\ref{thm:lb2} adapts that argument to
mass-parameterized coins, and Theorem~\ref{thm:vtaa} replaces gapped amplitude estimation by the
coherent CVaR test of Lemma~\ref{lem:cgt}. \citet{wang2023quantum}, extended in
\citet{wang2025quantum}, interpolate between this oracle and oracles that probe a single arm. With one
arm per query and Bernoulli rewards, they identify the best arm with $\Ot(\sum_i\Delta_i^{-1}\log(1/\delta))$
queries, a factor $\Delta_i^{-1}$ per arm below classical sampling, and prove a lower bound of the same
order. With $m$ arms per query, a partition-based algorithm interpolates towards $\Ot(\sqrt{H})$ at
$m=K$ and is optimal, up to logarithmic factors, among algorithms that fix the partition in advance. Theorem~\ref{thm:bai}, at
$\Ot(\sum_i\alpha^{-1/2}\Delta_i^{-1})$ with $K$ separate oracles, is the CVaR counterpart of their
one-arm case, and Theorem~\ref{thm:vtaa} of the case $m=K$; we have not examined whether
Lemma~\ref{lem:cgt} can replace their subroutine at intermediate $m$.

Two further models delimit what quantum access buys. In the multi-armed quantum bandits of
\citet{lumbreras2022multiarmed}, the environment is an unknown quantum state, each arm is an observable
measured on a fresh copy, and the learner sees classical outcomes; regret then has lower bounds of
order $\sqrt{T}$, as classically. \citet{buchholz2025multi} model arms as quantum channels that contain
classical randomness, so that the randomness of the reward cannot be queried coherently even though the
arms can, and show that the query complexity is then the classical one. Both mark the boundary of the
qsample assumption of Section~\ref{sec:impl}: our speedups, like those of every algorithm in this
appendix, need coherent access to the randomness that generates the reward.

\paragraph{Regret.} \citet{wan2023quantum} obtain regret polylogarithmic in $T$ for multi-armed and
stochastic linear bandits, against the classical $\Omega(\sqrt{T})$, by replacing empirical means with
quantum mean estimates in upper-confidence-bound algorithms and charging one unit of regret per query,
the convention of Theorem~\ref{thm:regret}. The same template has been extended to heavy-tailed rewards
\citep{wu2023quantum}, kernelized bandits \citep{dai2023quantum,hikima2024quantum}, Lipschitz bandits
\citep{yi2026quantum} and objectives non-linear in the action \citep{siam2026quantum}.
\citet{li2022quantum} combine quantum simulated annealing, a quantum hit-and-run walk and quantum mean
estimation to optimize approximately convex functions on $\R^n$ with $\Ot(n^3)$ queries, and obtain
$\Ot(n^5\log^2 T)$ regret for zeroth-order stochastic convex bandits. \citet{su2025quantum} give
quantum algorithms for bandits with knapsacks, the first quantum bandit results with resource
constraints: the problem-independent regret improves by a factor $1+\sqrt{B/\mathrm{OPT}_{\mathrm{LP}}}$
for budget $B$ and linear-programming optimum $\mathrm{OPT}_{\mathrm{LP}}$, and the problem-dependent
regret improves quadratically in its problem-dependent parameters through an inexact quantum
linear-program solver. Risk enters such a problem only through constraints on expected consumption,
whereas a CVaR objective changes what is optimized.

On the lower-bound side, \citet{liu2026quantum} prove minimax lower bounds $\Omega(K\log(T/K))$ for
quantum multi-armed bandits and $\Omega(d\log(T/d))$ for finite-action quantum linear bandits, which
answer whether regret independent of $T$ is possible, and give an elimination algorithm whose regret is
nearly linear in $d$ when $K$ is polynomial in $d$. \citet{liu2026regret}, the closest work to ours in
time and in aim, prove $\Omega(d^{3/2}\log(1+T/d^{3/2}))$ for general action sets through a posterior
Fisher information bound for adaptive queries with quantum memory, so the $d^{3/2}$ dependence of
existing upper bounds is necessary. They also build a phase-estimation mean estimator with small bias
and controlled tails, and for a fixed action set of size $K$ their Soft-G-Elim attains
$O(d\log T\log(dT)\sqrt{\log(KT)})$ while QG-Elim reduces the last factor to
$\min\{\sqrt{\log(KT)},\sqrt{d}\}$. Their results and ours settle different coordinates of the same
question, which rates quantum access attains once lower bounds are in place: theirs the dimension of a
linear model of the mean, ours the accuracy and tail level of a risk measure. Combining the two needs
care. CVaR is translation-equivariant, $\CVaR_\alpha(c+X)=c+\CVaR_\alpha(X)$, so if the reward of
action $x$ is $\langle x,\theta\rangle+\eta$ with noise $\eta$ whose law does not depend on $x$, then
$\CVaR_\alpha$ of the reward is $\langle x,\theta\rangle+\CVaR_\alpha(\eta)$ and the CVaR ordering of
actions is the mean ordering. A risk-sensitive linear bandit therefore needs a model in which the tail,
not only the mean, depends on the action; the CVaR of an action is then no longer linear in an unknown
parameter, and the experimental-design arguments behind their elimination algorithms do not apply
directly.

\paragraph{Quantum reinforcement learning.} \citet{wang2021rl} give quantum algorithms for discounted
Markov decision processes with a quantum generative model, with quadratic speedups in the accuracy,
the effective horizon and the number of actions, and a matching lower bound for computing the optimal
$Q$-function. \citet{zhong2024provably} give the first online exploration algorithms for quantum
reinforcement learning with logarithmic worst-case regret, $O(\mathrm{poly}(S,A,H,\log T))$ for tabular
processes, and extend them to linear mixture models. Both optimize expected return. Risk-sensitive
criteria such as the CVaR of the return, studied classically by \citet{chow2015risk}, have to our
knowledge not been treated with quantum access; the estimator of Section~\ref{sec:est} is one possible
ingredient.

\paragraph{Classical risk-aware bandits.} \citet{sani2012risk} introduce risk-averse bandits with a
mean-variance criterion. \citet{galichet2013exploration} take the CVaR of each arm as its quality,
motivated by energy management; \citet{cassel2018general} give a general approach to regret
minimization under risk criteria that are functionals of the reward distribution;
\citet{tamkin2019distributionally} develop distributionally-aware exploration for CVaR; and
\citet{baudry2021optimal} give Thompson sampling algorithms for CVaR bandits with bounded rewards that
are the first to attain the asymptotic lower bound. For pure exploration, \citet{kagrecha2019distribution}
select the arm optimizing a linear combination of mean and CVaR with a fixed budget, without prior
knowledge of the reward distributions, which may be heavy-tailed, and \citet{agrawal2021optimal} give
asymptotically optimal fixed-confidence algorithms for tail-risk measures. CVaR concentration is
developed by \citet{brown2007large}, \citet{thomas2019concentration}, \citet{bhat2019concentration} and
\citet{mhammedi2020pac}, and \citet{tan2022survey} survey the area. The classical estimator of
Proposition~\ref{prop:classical} uses $O(\alpha^{-1}\eps^{-2}\log(1/\delta))$ samples;
Lemma~\ref{lem:estp} improves the dependence on both $\alpha$ and $\eps$, and Theorem~\ref{thm:lb1}
shows that neither can be improved further, up to logarithmic factors.

\paragraph{Quantum estimation of means and risk measures.} \citet{montanaro2015quantum} gives quantum
mean estimators with quadratic speedups for bounded variables and for variables of bounded variance,
\citet{hamoudi2019quantum} estimate means to relative error at a cost linear in the ratio of standard
deviation to mean, \citet{kothari2023mean} sharpen estimation under bounded variance, and
\citet{cornelissen2022near} extend estimation to vector-valued variables, with an advantage only once
the number of queries exceeds the dimension. The $\sqrt{\alpha}$ gain of Lemma~\ref{lem:estp} has the
same source as the relative-error estimators: the error of amplitude estimation scales with the square
root of the amplitude, and the shortfall amplitude at the quantile is at most $\alpha$. In finance,
\citet{stamatopoulos2020option} price options by amplitude estimation, \citet{woerner2019quantum}
estimate VaR and CVaR, \citet{skarlatos2025quantum} estimate CVaR subgradients, and
\citet{blanchet2025nonlinear} treat nested expectations; Appendix~\ref{app:compare} compares the CVaR
estimators among these.

\paragraph{CVaR in variational quantum algorithms.} \citet{barkoutsos2020improving} replace the
expected energy in variational quantum optimization by the CVaR of the sampled energies and report
faster convergence to better solutions on combinatorial problems. There CVaR aggregates measurement
samples as a training objective, without an oracle model or a query-complexity analysis; here it is the
quantity to be estimated, from oracle access, to a certified accuracy.